\documentclass[10pt,letterpaper,twocolumn]{article}
\pdfoutput=1
\usepackage[T1]{fontenc}
\usepackage[utf8]{inputenc}
\usepackage[letterpaper,left=.72in,right=.72in,top=.72in,bottom=.8in,columnsep=.24in,footskip=.4in]{geometry}
\usepackage{amsmath,amsthm}
\usepackage{newtxtext,newtxmath}
\usepackage[activate={true,nocompatibility}]{microtype}
\usepackage{graphicx,array,xcolor}
\PassOptionsToPackage{hyphens}{url}
\usepackage[numbers,square,comma,sort&compress]{natbib}
\usepackage[font=footnotesize,labelfont=bf,labelsep=period,skip=4pt]{caption}
\usepackage[compact]{titlesec}
\usepackage[hidelinks]{hyperref}
\hypersetup{pdftitle={StreamingRUA: Physical Choices Are All You Need for Streaming Robot-Use Agents},pdfauthor={Ruotong Wang},pdfkeywords={streaming robot-use agents, full-duplex language models, real-time robot control, language model latency, reachability, physical choices, last reversible moment}}
\titleformat{\section}{\normalfont\large\bfseries\raggedright\hyphenpenalty=10000}{\thesection}{.6em}{}
\titleformat{\subsection}{\normalfont\normalsize\bfseries\raggedright\hyphenpenalty=10000}{\thesubsection}{.6em}{}
\titlespacing*{\section}{0pt}{1.6ex plus .6ex minus .2ex}{.7ex plus .2ex}
\titlespacing*{\subsection}{0pt}{1.3ex plus .5ex minus .2ex}{.5ex plus .2ex}
\titlespacing*{\paragraph}{0pt}{.9ex plus .3ex minus .1ex}{.6em}
\renewenvironment{abstract}{\begingroup\noindent\textbf{Abstract.}\ \ignorespaces}{\par\endgroup}
\newcommand{\eqfit}[1]{\sbox{\fitbox}{#1}\ifdim\wd\fitbox>\dimexpr\linewidth-2.5em\relax\typeout{FITTED eq \the\inputlineno: \the\wd\fitbox}\resizebox{\dimexpr\linewidth-2.5em\relax}{!}{\usebox{\fitbox}}\else\usebox{\fitbox}\fi}
\usepackage{etoolbox}
\newcommand{\tightdisplays}{\abovedisplayskip=3.5pt plus 1.5pt minus 1pt\belowdisplayskip=3.5pt plus 1.5pt minus 1pt\abovedisplayshortskip=1.5pt plus 1pt\belowdisplayshortskip=3pt plus 1pt minus 1pt}
\apptocmd{\normalsize}{\tightdisplays}{}{\typeout{SPACING PATCH SKIPPED}}\apptocmd{\small}{\tightdisplays}{}{\typeout{SPACING PATCH SKIPPED}}
\renewenvironment{proof}[1][Proof]{\par\addvspace{3pt plus 1pt}\noindent\textit{#1.}\hspace{.5em}\ignorespaces}{\par\addvspace{3pt plus 1pt}}
\newtheoremstyle{tight}{4pt plus 1pt minus 1pt}{4pt plus 1pt minus 1pt}{\itshape}{}{\bfseries}{.}{.5em}{}
\theoremstyle{tight}
\AtBeginEnvironment{quote}{\topsep=2pt\partopsep=0pt\parsep=2pt}
\AtBeginEnvironment{enumerate}{\topsep=2pt\partopsep=0pt}
\newtheorem{theorem}{Theorem}
\newtheorem{lemma}{Lemma}
\newtheorem{proposition}{Proposition}
\newsavebox{\fitbox}
\newcommand{\fits}[1]{\sbox{\fitbox}{#1}\ifdim\wd\fitbox>\linewidth\typeout{FITTED \the\inputlineno: \the\wd\fitbox}\resizebox{\linewidth}{!}{\usebox{\fitbox}}\else\usebox{\fitbox}\fi}
\begin{document}
\twocolumn[{\centering
\vspace*{-14pt}
{\LARGE\bfseries StreamingRUA: Physical Choices Are All You Need\\[2pt]for Streaming Robot-Use Agents\par}
\vspace{9pt}
{\large\bfseries Ruotong Wang\par}
\vspace{2pt}
Rutgers University\\
New Brunswick, NJ, USA\\
\href{mailto:rw.wang@rutgers.edu}{rw.wang@rutgers.edu}\par
\vspace{7pt}
\includegraphics[width=\textwidth]{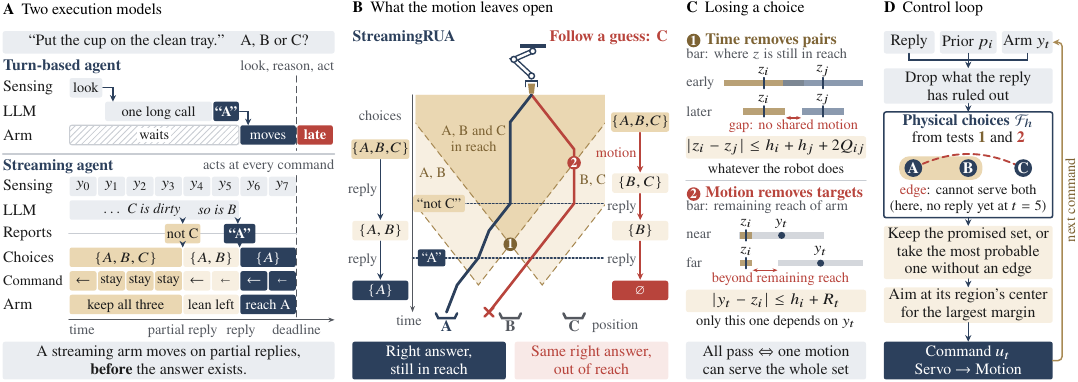}
\captionof{figure}{\textbf{How a streaming agent keeps its choices while the model reasons.} Three trays, eight commands, and a model that says ``not C'' after the fourth and ``A'' after the sixth. A. A turn-based arm waits for the full reply. StreamingRUA acts at every command, and its choices shrink only as the reply rules trays out. B. Two streaming arms receive the same reply. Shading marks where one motion can still end at whichever of the named trays is requested. (1) From here on no motion keeps both A and C. (2) Here the guess has given up A. C. The two conditions of Theorem~\ref{thm:law}, for a target $z_i$ with tolerance $h_i$. $R_t$ is the motion left now, and $Q_{ij}$ the motion left once the reply separates $i$ from $j$. D. The computation behind each command $u_t$, from the prior $p_i$, the reply and the arm position $y_t$. All paths and sets follow from Theorem~\ref{thm:law}.}
\label{fig:overview}\par}\vspace{6pt}]
\begin{abstract}
A streaming robot-use agent moves while its large language model (LLM) is still deciding what to do. Because of model latency, the motion comes before the answer and uses up the robot's ability to carry the answer out. We ask which future requests stay within its power. Under a fixed reporting protocol, the sets of requests that one policy can keep achievable, the robot's \emph{physical choices}, determine the best guaranteed success for every prior over requests. They shrink in two ways. Each command shared before a report makes more pairs of requests incompatible, whatever the motion. The motion itself takes single requests out of reach. For independently bounded axes, one separation law gives the exact condition for both. On seven simulated arms, one motion serves two requests in 92.5\% of cases on one side of the predicted boundary and in 2.4\% on the other. Once a request is named, the outcome follows its margin, the reach left to spare when the report arrives. The sign of the margin classifies 98.9\% of outcomes across five controllers on a Panda arm, and a rule that maximizes margin closes the gap between two planners that predict the same success. The law also forecasts when preserving choices begins to pay on an actuator with hidden lag and backlash. With a full-duplex model that hears a correction while it speaks, the resulting controller keeps the final request reachable 0.78~s longer than following the latest command. Finally, hearing a correction early differs from having to act on it early. In a catching task, turning 10~ms later raises success by 12.34 points, mostly because the arm then clears a falling parcel. An instruction is worth what the robot's motion has left it able to change.
\end{abstract}
\sloppy
\section{Introduction}\label{sec:intro}
A robot that keeps moving while a model is still thinking begins to decide before it has been told what to decide. In 384 simulated insertions, a Panda arm lowers a pin into a spring-mounted slot while Gemini Live interprets a request to shift it left or right. Gemini named the requested side correctly every time. At real time not one insertion succeeded. When we slowed the world so that each simulated second lasted eight wall seconds, 57 of 64 did (Table~\ref{tab:clock}). The replies were equally correct and took about equally long in wall time. What differed was how far the arm had moved before they took effect.

The failures at the two fastest clocks look identical but have different causes. At real time ($k=1$), the contact force had already exceeded its limit in 63 of 64 trials when the reply took over, and no later motion could rescue them. At half that speed ($k=2$), no trial had exceeded the limit. Shifting the pin directly still failed all 64 times, but a controller that backs the pin off while shifting it completed 56 when given the same replies. The same correct reply was therefore worthless at $k=1$, useful at $k=2$ only with the right motion, and usually enough at $k=8$.

\begin{table}[ht]
\centering\small\setlength{\tabcolsep}{2.7pt}
\caption{\textbf{The same correct answer, at six speeds of the world.} Each column has 64 sessions, all naming the correct side. The clock ratio $k$ is wall seconds per simulated second. The request is sent at 0.76~s of simulated time. Dispatch lag runs from there to the first command that uses the reply. In the last row the reply may move the arm only from 1.22~s. Completion requires a stable seat with no force violation (Appendix~\ref{app:streaming}).}
\label{tab:clock}
\fits{\begin{tabular}{lrrrrrr}\hline
Clock ratio $k$ &1&2&4&8&16&32\\\hline
Median reply time (wall ms)&739&757&741&745&751&748\\
Median dispatch lag (simulated ms)&740&380&190&100&50&30\\
Completed, reply used at once &0/64&0/64&5/64&57/64&64/64&64/64\\
Completed, reply held to 1.22 s &0/64&0/64&0/64&0/64&0/64&0/64\\\hline
\end{tabular}}
\end{table}

\paragraph{The problem of a streaming agent.}
In a turn-based robot-use agent (RUA), the model answers and then the robot acts. A robot-use agent is \emph{streaming} when its arm moves while information is still arriving, and that information can still change the motion under way (Figure~\ref{fig:overview}). An agent that only sends out its plan piece by piece streams its output. Its request and observations are fixed before the model begins. Part of a streaming agent's motion is spent before the answer exists. Control by a streaming language model is therefore a problem of its own, for three reasons. First, inference sets when the answer arrives, so a correct answer can be useless and accuracy alone does not give its value. Second, until a report such as the model's reply separates two requests, the arm must issue the same commands for both. Third, a digital agent can often discard a speculative step, but an arm may be unable to undo a motion in time. We therefore ask: \emph{which future requests can a single causal policy keep jointly achievable?} Every target may be within reach while no single motion keeps them all there. The answer develops in five steps.
{\setlength{\leftmargini}{1.4em}\begin{enumerate}\setlength{\itemsep}{1pt}\setlength{\parskip}{0pt}
\item \textbf{What can be lost?} The family of jointly achievable request sets. Nothing coarser determines the best guaranteed success (Section~\ref{sec:choices}).
\item \textbf{How is it lost?} Time shared before a report removes pairs of requests, and motion removes single ones (Section~\ref{sec:law}). The predicted boundary for pairs appears on seven simulated arms (Section~\ref{sec:boundary}).
\item \textbf{Why do some achievable requests still fail?} Execution error uses up their margin, so how a planner breaks ties matters (Section~\ref{sec:margin}).
\item \textbf{When does staying uncommitted pay?} Within a window of report delays, whose opening the law forecasts (Section~\ref{sec:window}).
\item \textbf{What is a faster response worth?} Earlier access to a correction can only help an optimal controller. An obligation to act on it earlier can hurt (Section~\ref{sec:moment}).
\end{enumerate}}
The resulting controller, StreamingRUA, selects the most probable set of requests that one motion can serve and keeps it achievable with the largest margin.

\paragraph{Streaming runtimes.}
GhostShell dispatches commands while the model is still writing~\citep{gong2025ghostshell}. SpecRUA speculates on tool calls and leaves every action to the main model~\citep{SpecRUA2026}. AsyncRUA starts on a forecast command and corrects it when the model answers~\citep{AsyncRUA2026}. Other systems move during incremental language or action inference~\citep{Abrams2025,Hough2016,Black2025}. Agents fall into four levels. They wait for a complete plan (L0), dispatch commands while the model is still generating (L1), accept corrections during motion (L2), or hold a session in which the model receives new input while it emits output (L3, Appendix~\ref{app:streaming}). From L1 upward, inference overlaps with motion. The value of late replies has been measured for automated laboratories~\citep{barazandeh2026late}, and in robot control, inference latency determines which physical deadlines a correct answer can still meet~\citep{Wang2026seconds}. We ask what an answer can still change once the arm has moved, and derive how late it may come.

\paragraph{The value of a pending answer.}
The value of information compares what observations reveal~\citep{Blackwell1953,Howard1966,Greenshtein1996,Whitmeyer2024}. For control, what a report must reveal depends on the actions it informs. Two states can share a report exactly when one safe and timely policy serves both~\citep{Wang2026fast}.

Reachability and viability describe which states remain attainable~\citep{Aubin2001,Mitchell2005,Blanchini1999}, and deferred-decision planning keeps candidate targets reachable for longer~\citep{Elango2025,Isele2025}. A motion committed before the next observation can remove goals that were still reachable~\citep{Wang2026look}. Belief and reach together still do not price a pending answer. We index achievable request sets by these shared commands, which prices information and motion in the same units.

\section{Physical Choices}
\label{sec:choices}
Index the possible requests by a finite set $I$. A request consists of a goal and the sequence of reports that would reveal it, including their timing and any silence. For example, two requests may ask for a left and a right target, look the same while the model is silent, and be separated by a reply after the fourth command. As long as the reports of two requests agree, the robot must give both the same command.

Let $h$ be a public history, meaning everything the robot has observed and been told so far. Let $\mathcal F_h$ contain every $S\subseteq I$ for which \emph{one} causal policy completes each request in $S$ under every disturbance within known bounds. We call $\mathcal F_h$ the robot's physical choices at $h$. It is closed under taking subsets. If request $i$ has weight $p_i\ge0$ and $p(S)=\sum_{i\in S}p_i$, the largest total probability, or \emph{mass}, that one policy can guarantee is
\begin{equation}\eqfit{$\displaystyle V_h(p)=\max_{S\in\mathcal F_h}p(S).$}\end{equation}

\begin{theorem}[What an instruction can be worth]
\label{thm:value}
Fix the reporting protocol, and let two histories $h$ and $h'$ have the same remaining requests. Then $V_h(p)=V_{h'}(p)$ for every $p\ge0$ if and only if $h$ and $h'$ have the same maximal jointly achievable sets.
\end{theorem}
\begin{proof}
The maximal sets determine $\mathcal F_h$ by closure and hence every value. Conversely, the uniform prior on a nonempty $S$ has value one exactly when $S\in\mathcal F_h$, so equal values force equal families.
\end{proof}

Any summary of the past that gives the right value under every prior must therefore determine this family.

\paragraph{Belief and reach do not fix the value.}
Two equally likely point targets lie at $\pm1$. The arm starts at the origin and can move one unit per command for two commands. If the report comes after one command, holding still serves both targets and the value is one. If it comes after two, both moves are already spent, so no motion serves both and the value is one half. The belief is the same in the two cases, and so is the set of reachable targets. Only the family of joint choices differs, and here the protocol alone changed it.

\paragraph{From value to action.}
Histories with equal value can still require different actions. With a target at zero and one unit command left, positions $-1$ and $1$ offer the same choice and need opposite commands. Let $U_h(S)$ be the first commands that keep $S$ guaranteed at $h$. Suppose a controller cannot tell apart the histories in a class $C$, all of equal value. Under each prior, one first command is optimal for all of them exactly when every maximal $S$ can be kept by a single command common to the class, $\bigcap_{h\in C}U_h(S)\ne\varnothing$ (Appendix~\ref{app:sufficiency}). A streaming controller therefore has to carry two things, the choices that remain and the direction in which they lie. When the family is too large to compute, a smaller family with known policies and a larger one that contains it bracket the value (Appendix~\ref{app:margin}).

\section{The Separation Law}
\label{sec:law}
\paragraph{Setting.}
On each axis the position follows $y_{t+1}=y_t+b_tu_t+w_t$ for $0\le t<T$. Here $|u_t|\le1$ is the command, $b_t$ is its \emph{authority}, the largest displacement it can produce, and $|w_t|\le e_t$ is a disturbance observed through the next state. A report precedes each command, and later reports only separate requests further. Two requests \emph{share} command $t$ if their reports still agree when it is issued, so both must receive the same command. Request $i$ is completed when $|y_T-z_i|\le h_i$ on every axis, where $z_i$ is its target and $h_i$ its tolerance. Define
\begin{equation}\eqfit{$\displaystyle R_t=\sum_{s\ge t}(b_s-e_s),\quad q_t=R_{t+1}-e_t,\quad Q_{ij}=\min_{\substack{t:\ i,j\text{ share}\\ \text{command }t}}q_t .$}\end{equation}
$R_t$ is the total authority from command $t$ onward, net of disturbances. $q_t$ is what remains after command $t$ and its disturbance. $Q_{ij}$ is the smallest such remainder over the commands that $i$ and $j$ share. An empty minimum is infinite, and $i=j$ is included.

\begin{theorem}[Separation law]
\label{thm:law}
One causal policy guarantees every request in $S$ if and only if, on every axis and for all $i,j\in S$,
\begin{equation}\eqfit{$\displaystyle |y_0-z_i|\le h_i+R_0,\qquad |z_i-z_j|\le h_i+h_j+2Q_{ij}.$}\end{equation}
\end{theorem}
\begin{proof}[Proof idea]
Work backward from the deadline. The positions that keep $S$ achievable after command $t$ form the interval
\begin{equation}\eqfit{$\displaystyle W_t(S)=\Big[\max_{i\in S}(z_i-h_i)-q_t,\ \min_{i\in S}(z_i+h_i)+q_t\Big].$}\end{equation}
Expanding it by $b_t$ gives the interval required one command earlier, which closes the induction. Intervals on a line intersect as soon as they intersect in pairs, so nonemptiness reduces to the stated test. Projecting the center of $W_t$ onto the currently reachable interval gives a legal command at every step. Axes combine because their commands are independent. Appendix~\ref{app:law} gives the full induction.
\end{proof}

The first condition says that each target is within reach. The second says that two targets lie close enough for one motion to serve both until a report separates them. Applied to one request ($i=j$), it checks that later commands can correct any disturbance to within the tolerance. Only the first condition contains the position. Shared time therefore removes pairs whatever the motion, and motion removes single requests. If a target is known only within a radius $\eta_i\le h_i$ that later observations do not refine, replacing $h_i$ by $h_i-\eta_i$ keeps the law exact.

\paragraph{The price of silence.}
Without disturbance, $Q_{ij}$ is the authority left after the last command that $i$ and $j$ share. If their report is delayed past one more command, the largest separation that one motion can serve shrinks by exactly $2b_t$. This holds whatever the robot does with that command, even nothing. Silence has a cost in meters, set by the actuator.

\paragraph{A deadline for the answer.}
Without disturbance, two individually achievable requests can both be served only if they are told apart after command
\begin{equation}\eqfit{$\displaystyle t^*_{ij}=\max\big\{t:\ 2R_{t+1}\ge |z_i-z_j|-h_i-h_j\ \text{on every axis}\big\}$}\end{equation}
at the latest, or before the first command if no $t$ qualifies. A later report may be perfectly accurate and still cannot serve both. How fast a model must be is thus a property of the requests and the actuator, computable before the model is chosen.

With disturbance, $R_{t+1}$ is replaced by $\min_{s\le t}q_s$, because an early disturbance can be the hardest to correct. Checking only the last shared command misjudged 546 of 20,000 random cases, and the full law agreed with independent backward recursion on all of them (Appendix~\ref{app:law}).

\paragraph{The controller.}
The law turns selection into a graph problem and execution into a projection.
\begin{quote}\setlength{\emergencystretch}{2em}\small
\textbf{StreamingRUA, at each command}\\
1. Update the position $y_t$ (on an arm, where it would come to rest without further commands, Section~\ref{sec:boundary}) and restrict to requests consistent with the reports so far.\\
2. Drop requests that fail the law on their own, and join two by an edge if they fail it together. Select the most probable set $S$ without an edge, or keep the promised set while it remains feasible.\\
3. Aim for the center of $W_t(S)$, clipped to the reachable box.
\end{quote}
We call the set selected at the start the controller's \emph{promise}. A promise is broken when the request finally named belongs to the set and is not completed. Planning with a \emph{reserve} $e_t>0$ holds authority back against error, at the price of promising less. The version with $e_t=0$ is nominal. The controller stores only the conflict graph, the offsets of the requests, the remaining authority, the weights and the promise. Without disturbance the edges never change, and only the reach test depends on the measured position (Appendix~\ref{app:sufficiency}). Updating one target costs $O(nd)$ for $n$ requests on $d$ axes, and selection is exponential in the worst case.

\begin{figure*}[t]
\begin{minipage}[c]{.752\textwidth}\includegraphics[width=\linewidth]{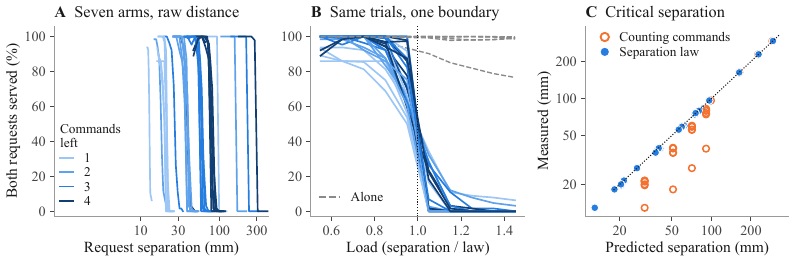}\end{minipage}\hfill
\begin{minipage}[c]{.236\textwidth}\captionsetup{font=scriptsize,skip=0pt}\caption{\textbf{One boundary for seven arms.} A. How often one motion serves both requests, against the distance between them. Each curve is one arm with a given number of commands left after the report. B. The same trials against load, the separation beyond tolerance divided by what the remaining commands can cover. The law predicts the boundary at 1. Dashed lines show requests attempted alone. C. Measured critical separation, where joint success ends, against two predictions: the law, and counting each command as one nominal step. Pairs count only when both requests succeed alone.}
\label{fig:boundary}
\end{minipage}
\end{figure*}

\paragraph{Where pairs stop being enough.}
Pairwise reasoning relies on independent axes. When axes share one bounded command, let each unit disk be the positions from which one request can still be completed. Three such disks at the corners of an equilateral triangle of side 1.9 meet in pairs and have no common point, so any two requests can be served and all three cannot. The family $\mathcal F_h$ and Theorem~\ref{thm:value} still apply there, but conflicts can involve three requests at once.

\section{Where One Motion Stops Serving Two Requests}
\label{sec:boundary}
Take two requests that the arm can complete separately. As they move apart, there should be a separation beyond which no shared motion serves both. That separation should depend only on the authority left when the report arrives.

\paragraph{Measuring authority.}
Authority has to be measured, because an arm does not move exactly one unit per command. We express distance in nominal steps, the displacement one full command would ideally produce, 32~mm on Fetch and 10~mm on the other arms. We apply one command followed by zeros and record the displacement $K_j$ after $j$ ticks, where one tick is one command interval. If the effects of successive commands add, the measured position $x_t$ and the commands already issued tell where the arm will end up with no further input,
\begin{equation}\eqfit{$\displaystyle y_t=x_t+\sum_{s<t}(K_{T-s}-K_{t-s})u_s.$}\end{equation}
From here on, $y_t$ denotes this projected endpoint. It obeys the model of Section~\ref{sec:law} with $b_t=K_{T-t}$, up to a known drift. With one or eight ticks remaining, a command contributes 0.55 or 1.23 nominal steps on Panda and 0.95 or 1.02 on Fetch.

\paragraph{Experiment.}
We use Fetch, the Meta-World Sawyer, and the RoboSuite Panda, UR5e, IIWA, Kinova3 and Jaco. A \emph{layout} is one random placement of the requests. On 64 layouts per arm we place two requests in a random direction and reveal which one is wanted after 2, 4 or 6 shared commands, with 1 to 4 commands left. Before the report, the arm always aims midway between the two. We analyze pairs whose requests both succeed alone.

To compare arms, we divide the separation that tolerance does not cover by what the remaining commands can cover. This ratio is the \emph{load},
\begin{equation}\eqfit{$\displaystyle \ell=\max_k\frac{|z_1-z_2|_k-h_1-h_2}{2Q_k},$}\end{equation}
where $Q_k$ is $Q_{12}$ on axis $k$ without disturbance, that is, the summed authority of the commands left after the report. The law places the boundary at $\ell=1$ on every arm. Under the law, aiming midway is optimal. The law therefore predicts success with this motion below the boundary and failure with any motion above it.

\paragraph{A shared boundary.}
In raw distance the arms have no common scale (Figure~\ref{fig:boundary}A). The critical separation ranges from 13~mm for the Meta-World arm with one command left to 294~mm for Fetch with four. Expressed as load, the same trials fall on one boundary (Figure~\ref{fig:boundary}B). Averaged over arms, both requests succeed in 92.5\% $[91.3,93.7]$ of cases below it and 2.4\% $[1.8,3.1]$ above it. Attempted alone, both succeed for 98.3\% of all pairs. Between loads of 0.95 and 1.05, joint success drops from 76.2\% to 8.9\%.

Two regularities stand out. First, the boundary is set by the commands that remain and not by those already spent. Moving the report from two to six shared commands shifted the critical separation by at most 0.016 steps on average. Second, authority sets the boundary, not the number of commands alone. Counting each command as one nominal step errs by 1.0 to 3.7 steps on the six arms other than Fetch, and the law by 0.07 to 0.29.

The boundary can be read as a clock for the model. On Panda, whose commands last 50~ms, requests 39~mm apart can on average wait for their report until 100~ms before the motion ends. Requests 82~mm apart can wait only until 200~ms before it.

\begin{figure*}[t]
\begin{minipage}[c]{.752\textwidth}\includegraphics[width=\linewidth]{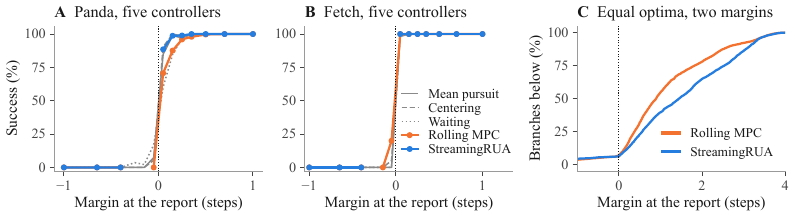}\end{minipage}\hfill
\begin{minipage}[c]{.236\textwidth}\captionsetup{font=scriptsize,skip=0pt}\caption{\textbf{The outcome is largely settled when the report arrives.} A--B. Success against the margin, the reach left to spare in nominal steps when the report arrives, for five controllers on the same 512 layouts per arm. C. Share of Panda branches below a given margin, for two planners that predict the same success. StreamingRUA leaves more margin. Bins with fewer than five branches are omitted.}
\label{fig:margin}
\end{minipage}
\end{figure*}

\paragraph{Authority has a direction.}
A few pairs are served beyond the boundary, mostly on Meta-World and UR5e. There the arm has more authority than the fitted value. To show this, we applied full commands in opposite directions after the same shared motion and recorded how far apart the arm could actually end. In about a third of the cases on these two arms, the measured distance exceeds the fitted authority by more than 2\%. These cases contain 77\% of the pairs served beyond the boundary on Meta-World and 97\% on UR5e (Appendix~\ref{app:boundary}).

An actuator weaker than its nominal gains shows the converse. With hidden backlash and lag, and only nominal gains given to the law, the boundary moves inward. At load 0.95 success is already between 2\% and 47\%, depending on how many commands remain. Here the authority measured by opposite commands restores the boundary, with 96.9\% success below it and 3.1\% above. A robot that overestimates its authority promises pairs it can no longer serve.

\section{The Margin Inside a Choice}
\label{sec:margin}
Beyond the boundary almost nothing survives. Inside it, some requests still fail. Once a request is named, only its individual condition in Theorem~\ref{thm:law} remains, and this is the condition that motion controls. We define the \emph{margin} of a request as the amount by which it satisfies that condition when the report arrives,
\begin{equation}\eqfit{$\displaystyle m_i=\min_k\big\{h_i+R_t-|y_t-z_i|_k\big\},$}\end{equation}
computed without disturbance from the measured state of the arm. A positive margin means that, by the law, the request is still reachable.

\paragraph{One curve for five controllers.}
We ran five controllers on the same 512 Panda layouts. Each layout has four to seven requests and eight commands, and the request is named after four to seven of them. StreamingRUA is the controller of Section~\ref{sec:law}. Rolling model predictive control (MPC) enumerates every subset of requests and, at each command, plans again for the highest nominal success. Mean pursuit tracks the expected target, centering tracks the middle of all requests, and waiting holds still. Running every controller once per possible request gives 14,195 outcomes, or branches.

The sign of the margin alone classifies 98.9\% of these branches (Figure~\ref{fig:margin}). Only 1.1\% of requests with negative margin succeed, against 99.8\% of those with at least 0.2 steps to spare. On Fetch the sign classifies 99.97\%. The controllers differ greatly in how they move, yet the sign classifies between 97.8\% and 99.6\% of the Panda outcomes of each. Most of what a policy does for the future is contained in the margin it hands to the report.

Between zero and 0.2 steps, execution error decides. Panda completes 86.1\% of these requests and Fetch 99.8\%.

\paragraph{Equal optima, unequal futures.}
A planner that maximizes nominal success, the success predicted without execution error, treats a margin of 0.01 and a margin of 1 alike. On every layout, rolling MPC and StreamingRUA agreed on the optimal value. Yet Panda success was 93.92\% for StreamingRUA and 91.18\% for MPC, a paired difference of 2.74 points $[2.05,3.43]$. StreamingRUA thus removes 31\% of MPC's failures $[25,37]$. Fetch gave 97.93\% and 97.90\%.

The gap follows the margin. Of 2,839 branches per planner, 77 succeeded only under StreamingRUA and four only under MPC. On those 77, the median margin was 0.26 steps under StreamingRUA and 0.04 under MPC. Over all branches it was 1.45 and 0.89.

The two planners break ties differently. Let $A$ be the box the arm can reach with the current command and $W$ the box where it must be to keep the selected set $S$ achievable. Both start with the midpoint of the overlap $A\cap W$. From the second command on, MPC keeps taking that midpoint, and StreamingRUA takes the point of $A$ nearest to the center of $W$. With $A=[-1,1]$ and $W=[0,2]$, MPC stops at 0.5, half a unit from losing $S$. StreamingRUA goes to 1, a full unit from losing it. No other rule leaves more room.

\begin{proposition}[Largest margin]
\label{prop:margin}
Let $W$ be the box of post-command positions that keep a compatible set $S$ achievable and $A$ the box reachable with the current command, with $A\cap W\ne\varnothing$. Projecting the center of $W$ onto $A$ maximizes, on every axis at once, the displacement that can follow the command without making $S$ infeasible. The largest such radius is $\min_k\{\tfrac12\mathrm{width}(W_k)-\mathrm{dist}(\mathrm{mid}(W_k),A_k)\}$.
\end{proposition}

We gave this rule to MPC on 256 new layouts in which all targets jumped by 0.25 steps along each axis when the request was named. Substituting this one rule raised MPC by 2.68 points $[1.56,3.81]$ on Panda and 1.74 $[0.93,2.56]$ on Fetch. With the rule in both planners, they matched on both arms. Without the jump the gains were 1.44 and zero. The advantage lies in how a tie is resolved, and any optimizer can adopt it. In Meta-World reach-v3, StreamingRUA completed 76.35\% of 512 layouts and rolling MPC 68.56\%, a gain of 7.79 points $[6.55,9.03]$, or 25\% fewer failures.

The law needs the authority the arm really has. On the 512 Panda layouts StreamingRUA completed 65.86\% when it counted commands, 79.22\% with the measured response for later commands only, and 93.92\% when that response also covered commands already issued. It planned a Panda episode in 0.52~ms, against 2.79~ms for rolling MPC (Appendix~\ref{app:pulse}).

\paragraph{When a message goes missing.}
Preserved choices can stand in for missing information. On 1,024 further Fetch layouts, one message names a group of requests and a later one the request itself. With both messages, StreamingRUA, mean pursuit and an MPC that minimizes the expected squared miss all completed 100\%. We then suppressed the first message. StreamingRUA completed 89.93\%, mean pursuit 82.61\% and MPC 81.08\%. The gain over MPC is 8.85 points $[7.76,9.95]$, or 47\% fewer failures $[44,49]$, with 0.42~ms of computation per episode against 6.73. Before execution, the law had named 475 requests that StreamingRUA would complete and mean pursuit would lose. It recovered 439 of them (Appendix~\ref{app:inspections}).

\paragraph{The price of a kept promise.}
Margin can also be bought in advance by promising less. We moved the Panda fixture by 0.17 steps in a random direction along each axis after every command, and varied the reserve $e$. Increasing it from 0 to 0.17 cut broken promises from 3.28\% to 0.28\% of all request mass. The share of promised mass that was completed rose from 96.49\% to 99.69\%. This reliability costs coverage. Requests worth 4.18 points were completed by the nominal controller but not promised with the reserve. Overall success changed by $-0.53$ points $[-1.54,0.48]$ (Figure~\ref{fig:window}C). Avoiding 3.00 points of broken promises for 0.53 points of success is worthwhile once a broken promise costs more than 0.18 of a completed task. On the requests promised at both settings, the reserve raised completion by 2.06 points of request mass $[1.17,3.09]$. In general, if $E$ is the event that every error stays within the reserve and $c$ the probability that the request is promised, a promise fails with probability at most $\Pr(E^c)/c$ (Appendix~\ref{app:margin}).

\section{When Staying Uncommitted Pays}
\label{sec:window}
Preserving choices has a cost of its own, since the arm delays its approach to the likeliest target. The law suggests that this cost is worth paying only within a window. If reports arrive early, all requests are still compatible and any reasonable motion succeeds. If they arrive very late, few pairs are compatible and little remains to preserve. In between, motion decides which requests survive.

\begin{figure*}[t]
\begin{minipage}[c]{.752\textwidth}\includegraphics[width=\linewidth]{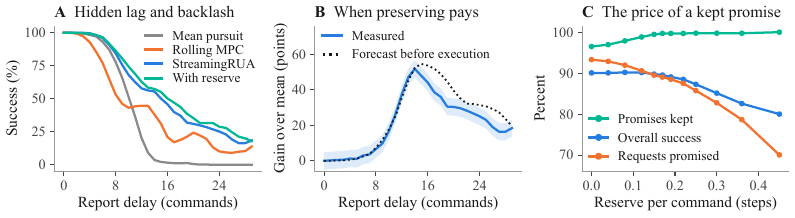}\end{minipage}\hfill
\begin{minipage}[c]{.236\textwidth}\captionsetup{font=scriptsize,skip=0pt}\caption{\textbf{When preserving pays, and what limits the forecast.} A. Success of four controllers on 1,024 layouts of an actuator with hidden lag, backlash and coupling, against the number of commands by which reports are delayed. B. Gain of StreamingRUA over mean pursuit, measured and forecast. The simultaneous 95\% band has radius 4.89 points. C. On 256 Panda layouts, a larger reserve makes fewer promises and keeps a larger share.}
\label{fig:window}
\end{minipage}
\end{figure*}

\paragraph{Forecasting the window.}
We tested this on an independently designed three-axis actuator with retained velocity, saturation, backlash and cross-axis coupling, the one used in Section~\ref{sec:boundary}. The controllers know only its nominal gains. We made the forecasts for 1,024 new layouts before running the actuator. The success of StreamingRUA is forecast by the mass of the heaviest set that the law allows at the start, and that of mean pursuit by simulating it with the nominal gains.

The \emph{delay} is the number of commands by which the whole reporting schedule is shifted, within a horizon of 36. The gain over mean pursuit was predicted to exceed five points from a delay of eight commands, and did so at eight. It was predicted to peak at 15 and peaked at 14 (Figure~\ref{fig:window}B). At a delay of 12, mean pursuit completed 20.2\%, rolling MPC 44.7\%, StreamingRUA 57.8\% and, with reserve, 62.8\%. StreamingRUA led MPC at every delay from 2 to 29, by up to 31.3 points at 8, where failures fell from 46.9\% to 15.6\%.

\paragraph{Why the window closes early.}
The success of StreamingRUA was expected to stay above one half until a delay of 19 and fell below it at 16. At delay 16 the nominal controller promised 587 drawn requests and missed 125 of them. With reserve it promised 555, missed 41 and completed 514 requests instead of 469. Promises broke, in line with the measured authority of this actuator, which is only 79\% to 94\% of its nominal value (Appendix~\ref{app:boundary}). The reserve lowered the mean forecast error over all 30 delays from 7.02 to 1.29 points. The nominal law predicts where the gain begins, and broken promises account for its early decline. At a delay of 29, when no report can affect motion, StreamingRUA still completes 18.5\% by committing to one target (Appendix~\ref{app:forecast}).

\paragraph{A language model in the loop.}
The same tradeoff appears when the report is generated live. In FetchReach, a camera tracks four markers, one of them provisionally the target. The fixture shifts during motion, and a Qwen2.5-0.5B model reads an instruction naming the final marker while the arm keeps moving. Of 512 instructions, 128 confirm the provisional marker and 384 revise it. StreamingRUA completed 318. Pursuing the provisional marker and revising on receipt completed 126, a difference of 37.50 points $[33.01,41.99]$. The gain comes entirely from revisions, where the counts were 197 and 2. On confirmations they were 121 and 124. At these rates, staying uncommitted pays once more than about 4.41\% of instructions are revised.

Language sets its own limit. The model always read one marker as another, so two of the four equally frequent requests produced the same report. No motion serves two disjoint targets behind one report, so at most three of the four can succeed. Physical choices and distinguishable reports are complements, and neither replaces the other.

\paragraph{A window under contact.}
Where contact leaves no closed-form law, the choices can be learned. In FetchPush, the arm selects a pending motion by its predicted success, fitted on 1,024 calibration layouts. When the correction arrived at tick 42 of 50, selecting by geometry instead of by time alone raised completion on 512 new layouts from 74.41\% to 83.34\%, a gain of 8.93 points $[6.80,11.05]$. Four ticks earlier the change was $-1.17$ points $[-2.54,0.20]$ (Appendix~\ref{app:push}).

\section{The Last Reversible Moment}
\label{sec:moment}
So far the report came at a known time. A language model's latency varies, so we now let the report time be random, and ask what the robot gains from hearing sooner and from acting sooner.

Let request $i$ have probability $p_i$ and be revealed without error at a time $\tau$ with distribution function $F_i(t)=\Pr(\tau\le t\mid i)$, set independently of the robot's motion. While waiting, the robot follows a silent path $x$. Let $L_i(x)$ be the last tick at which the robot can leave $x$ and still complete $i$. We set $F_i(L_i)=0$ if no such tick exists, and $L_i=T$ if $x$ itself completes $i$. If no answer arrives in time to affect a command, set $\tau=T$, so that $F_i(T)=1$. A controller may ignore a report and continue along $x$.

\begin{theorem}[Last reversible moment]
\label{thm:moment}
Suppose the plant is deterministic and that, once told the request, the robot may execute any feasible motion. The optimal completion probability is
\begin{equation}\eqfit{$\displaystyle V^*=\max_x\sum_ip_i\,F_i\big(L_i(x)\big).$}\end{equation}
\end{theorem}
\begin{proof}
Every policy induces one silent path. A successful switch at $t$ can be copied after any earlier report by following that path until $t$, so the useful report times for $i$ are exactly those up to $L_i(x)$. Conversely, along a maximizing path, complete each request revealed in time. These never conflict, because request and time are then known.
\end{proof}

The theorem is again a statement about jointly achievable sets, now of pairs of a request and its report time (Appendix~\ref{app:moment}).
The mean response time does not appear. A faster model helps only if its answer more often arrives by $L_i$, and a better motion helps by moving $L_i$. Earlier access can never hurt an optimal controller, which is free to wait. An \emph{obligation} to respond immediately has no such protection.

\paragraph{Acting too soon.}
A simulated Panda carries a cup beneath four falling parcels and must catch the requested one. The parcels form two pairs, and each of two scanners can tell apart the members of one pair. The arm therefore heads for one scanner before it knows which parcel is wanted. The parcels are equally likely, and the request is named only after the turn. At 80~ms a correct report reverses the choice of scanner. After an exploratory sweep we fixed two controllers and tested them on 320 new layouts. One turns at once, and the other continues its original motion for 10~ms before turning. Scoring both directions and all four parcels gives 2,560 paired outcomes. Appendix~\ref{sec:bracket_checks} gives the full protocol.

\begin{figure*}[t]
\centering\small
\begin{minipage}[c]{.213\textwidth}\centering
\textbf{Turn at 80 ms}\par\smallskip
\includegraphics[width=.8\linewidth]{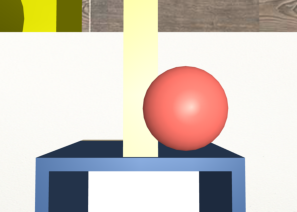}\par
\textnormal{Gap $-6.65$ mm}
\end{minipage}\hfill
\begin{minipage}[c]{.213\textwidth}\centering
\textbf{Turn at 90 ms}\par\smallskip
\includegraphics[width=.8\linewidth]{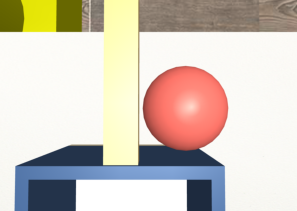}\par
\textnormal{Gap $+2.27$ mm}
\end{minipage}\hfill
\begin{minipage}[c]{.53\textwidth}\centering
\textbf{Gain from turning 10 ms later}\par\medskip
\fits{\begin{tabular}{lrr}\hline
Bracket contact & Gain (points) & 95\% interval\\\hline
Intact & 12.34 & [11.13, 13.55]\\
Disabled & 1.48 & [0.78, 2.23]\\\hline
\textbf{Difference of the two gains} & \textbf{10.86} & \textbf{[9.65, 12.07]}\\\hline
\end{tabular}}\par\medskip
\footnotesize 320 layouts, 2,560 paired outcomes per condition.
\end{minipage}
\caption{\textbf{Turning sooner closes a path that waiting keeps open.} Both controllers receive the same correct reversal at 80 ms. Left, one layout at 506 ms. The gap is the predicted minimum clearance between the cup's bracket and the neighboring parcel. Right, most of the gain disappears without bracket collisions.}
\label{fig:contact}
\end{figure*}

Turning later raised completion from 35.59\% to 47.93\%, a gain of 12.34 points. It rescued 366 outcomes and lost 50, helping on 239 layouts and hurting on 11. Collision explains most of the effect. The early turn sweeps the cup's bracket through the path of the neighboring parcel, and predicted clearance identified all 350 contacts. With only bracket collisions disabled, the gain fell to 1.48 points (Figure~\ref{fig:contact}).

\paragraph{Access and obligation.}
Theorem~\ref{thm:moment} lets us price the two separately. Let $V_t$ be the best completion probability when the robot must keep its original motion until $t$ and may act freely afterward. The later turn completed 1,227 of 2,560 outcomes, which bounds $V_{90}$ from below. A controller free at 80~ms can imitate one free at 90~ms, and by the time the pair is named no motion can still catch parcels from both pairs, which limits any policy to two of the four, so
\begin{equation}\eqfit{$\displaystyle 1227/2560\le V_{90}\le V_{80}\le 1/2.$}\end{equation}
On these layouts, being free to act 10~ms earlier is worth at most 2.07 points. The controller that must turn at once falls 12.34 to 14.41 points below the best one that is free at 80~ms. Lower latency therefore helps by adding an option and can hurt by removing one. A rule that waits unless only the later turn would collide uses the option. It gained 0.94 points $[0.55,1.37]$ over always waiting on 320 further layouts, and 2.58 $[1.76,3.48]$ when the parcels fell 12~ms earlier.

The same distinction holds for inference. We ran 256 further insertion requests with a different language model and a controller that, unlike the direct shift of Table~\ref{tab:clock}, holds position while it waits and backs the pin off while it shifts. With the arm held until 1.22~s in both cases, starting inference at the request instead of at 1.22~s raised completion from 0 to 61 of 64 at $k=8$. Letting the early replies also move the arm before 1.22~s changed no outcome (Appendix~\ref{app:streaming}). Thinking earlier created the choice, and for this controller moving earlier added nothing to it.

\paragraph{A report that says nothing by itself.}
Hearing sooner can matter even when a report carries no information about the request. Suppose a robot chooses a first motion, narrows its goals after a second report, and is then told the request. A first report, independent of the request, helps only to interpret what follows. Let $V$ be the best success when it arrives before the first motion, and $U$ when it arrives one motion later. With $n$ possible requests,
\begin{equation}\eqfit{$\displaystyle U\ge\frac{2V^2}{1+\sqrt n},$}\end{equation}
with equality attained at $V=1$ when $n$ is the square of a prime power. A robot that could always succeed can thus lose a fraction $(\sqrt n-1)/(\sqrt n+1)$ of its tasks. On a simulated Panda with 4, 9 and 16 goals the losses were $1/3$, $1/2$ and $3/5$ (Appendix~\ref{app:latehint}).

\paragraph{Exchanging information for motion.}
Information and motion can now be compared in one currency. Suppose the robot may turn at 80 or 90~ms and does not know which member of a pair is wanted. One upgrade is a report, before the turn, that names the member with accuracy $p$. Another is a third turning time at 85~ms. Let $B$ be the best success with neither upgrade, $I$ with a perfect report, and $C$ with the third time. A report whose accuracy $p\ge1/2$ is the same on every layout is worth exactly $(2p-1)(I-B)$ here (Appendix~\ref{sec:exchange}), so it beats the third time exactly when
\begin{equation}\eqfit{$\displaystyle p>p^*=\tfrac12\Big(1+\frac{C-B}{I-B}\Big),\qquad I>B.$}\end{equation}

\begin{table}[ht]
\centering\small\setlength{\tabcolsep}{4pt}
\caption{\textbf{The exchange rate between knowing and moving.} Catches gained out of 2,560 by each upgrade under two fall schedules. At report accuracy $p^*$ the two upgrades are equally valuable.}
\label{tab:exchange}
\fits{\begin{tabular}{lrr}\hline
& Original fall & 12 ms earlier\\\hline
Perfect report, $I-B$ & 26 & 138\\
Third turning time, $C-B$ & 6 & 114\\
Both together & 31 & 172\\
Break-even accuracy $p^*$ & 61.54\% & 91.30\%\\
\quad 95\% interval & [53.33, 73.81] & [85.13, 98.11]\\\hline
\end{tabular}}
\end{table}

Advancing the fall by 12~ms moved the break-even accuracy from 61.54\% to 91.30\% (Table~\ref{tab:exchange}). The same report with $p=80\%$ is therefore the better purchase on the first schedule and the worse one on the second. After the earlier fall, turning at 85~ms caught both parcels of a pair in 85 of 640 starts where 80 and 90~ms each caught only one, so no report was needed.

\section{When Motion Changes the Message}
\label{sec:feedback}
So far the report did not depend on how the robot moved. A camera on a moving arm breaks this assumption, since braking can keep two targets in reach while hiding the label that separates them. Let $K_x(z\mid i)$ be the probability of the complete message $z$, including its arrival time $t(z)$, when the arm follows $x$. A message counts only for requests that are plausible and still reversible when it arrives. With disjoint targets and no later information, the best success after following $x$ until the message is
\begin{equation}\eqfit{$\displaystyle V(x;K_x)=\sum_z\ \max_{i:\,L_i(x)\ge t(z)}p_iK_x(z\mid i),$}\end{equation}
where an empty maximum is zero. If messages kept these probabilities under a new motion $y$, the robot would gain $G=V(y;K_x)-V(x;K_x)$. The true gain differs from $G$ by at most
\begin{equation}\eqfit{$\displaystyle D=\sum_ip_i\,\mathrm{TV}\big(K_y(\cdot\mid i),K_x(\cdot\mid i)\big)$}\end{equation}
where TV is the total variation distance (Appendix~\ref{app:observation}). The new motion is therefore guaranteed to help whenever $D<G$, that is, when the choices it preserves outweigh what it can change in the messages. Reply times alone cannot certify this, since two motions can produce equally fast replies, one with perfect labels and one with coin flips.

\paragraph{Braking before the answer.}
Motion chosen before a reply can also buy time for it. In the task of Section~\ref{sec:moment}, a language model receives an update at 80~ms that confirms or reverses the choice of scanner. One controller brakes at once, before the content is known, and the other keeps moving toward the scanner chosen before the update. Both pick a side at 160~ms. With 64 wall seconds per simulated second, braking moved the median time at which a parcel of the opposite pair first became unreachable from 36.5 to 109~ms after the update. It completed 41.02\% of reversals against 0.78\%, and 35.55\% of confirmations against 44.92\%. If a fraction $q$ of updates are reversals, braking gains
\begin{equation}\eqfit{$\displaystyle 40.23\,q-9.38\,(1-q)$}\end{equation}
points, which is positive once $q$ exceeds 18.9\%. Staying at rest until 160~ms did better than both at even odds (Appendix~\ref{app:braking}).

\paragraph{Velocity closes choices first.}
The last reversible moment depends on speed as well as position. While the arm pursued the first scanner, 255 valid replies answered a reversal. Of these, 209 arrived while both parcels of the opposite pair were still within reach by position alone, and only nine while both still were once velocity was counted (Appendix~\ref{app:velocity}). Braking buys time by removing that velocity.

\paragraph{Extension: a full-duplex model in the loop.}
A full-duplex model hears a correction while it is still speaking. Nobody waits for a turn, and the deadline belongs to the motion alone. We connected Google's Gemini Live Duplex~1~\citep{GoogleDuplex} to a simulated Fetch arm that starts toward a site named first, while a caller changes or narrows the request by voice in 112 scenarios. Each controller has its own live session and sends images of its own arm. In 251 of the 336 sessions the model was speaking while the deciding word reached it. Before any session, the law predicted that StreamingRUA would keep the final request reachable 0.84~s longer than following the latest command. It did so for 0.78~s longer $[0.54,1.02]$, and the predicted direction held in 107 of 112 scenarios. Across all 128 layouts, each of the 72 extensions that the law predicted occurred. StreamingRUA matched the last reversible moment of exhaustive MPC to within 0.03~s with an eighth of the computation, 7.5~ms per episode against 61.9. A faster model can spend this time. In replays with the same commands 500~ms sooner, StreamingRUA completed twice as many requests as pursuit, 11.6\% against 5.7\%. With the right command at the end of the deciding word, it completed 62.5\% against 37.5\%, a gain of 25.0 points $[12.5,37.5]$ and 40\% fewer failures (Appendix~\ref{app:duplex}). A full-duplex model brings the command forward, physical choices move the deadline back, and an agent succeeds when the two meet.

\section{Discussion}
\paragraph{What the results say together.}
Shared time and motion settle which instructions a robot can still follow. The separation law gives the boundary of that ability, margin says how securely a request is held inside it, and the last reversible moment turns both into the value of a faster or more accurate model. A streaming agent should manage the set of requests its motion can still serve, not latency or belief alone.

\paragraph{What this changes in practice.}
Three measurements follow for any streaming robot. The first is its response to a single command. The second is the margin when a report arrives, which diagnoses a failure before the task ends. The third is the last reversible moment of each request, which states how fast a model must be.

\paragraph{Conclusion.}
The insertion robot of Table~\ref{tab:clock} was told the truth 384 times. Whether the truth was useful had been decided by its own motion. That decision can be measured, and it can be planned.

\section*{Broader impact}
Preserving the ability to follow a later correction could help operators interrupt a robot or prevent premature motion.

\begingroup\small\raggedright\bibliographystyle{IEEEtranN}
\bibliography{references}\endgroup
\clearpage
\appendix
\small
\par\addvspace{16pt}\noindent{\Large\bfseries Part I. Evidence for the main text}\par\nobreak\vskip3pt
\section{From findings to evidence}
\label{app:guide}
Part~I contains the proofs, protocols and complete results behind the main text, in the order of its argument. Part~II extends the theory and can be read separately. Table~\ref{tab:map} links each question of the main text to its evidence, and Table~\ref{tab:further} lists the extensions. Appendix~\ref{app:repro} collects seeds and software.

\begin{table*}[t]\centering\small\setlength{\tabcolsep}{4pt}
\caption{\textbf{Part I, evidence for the main text.} Each question, where the main text asks it, the evidence, the key result and the appendix with the complete record.}
\label{tab:map}
\begin{tabular}{@{}l>{\raggedright\arraybackslash}p{.235\textwidth}>{\raggedright\arraybackslash}p{.265\textwidth}>{\raggedright\arraybackslash}p{.275\textwidth}l@{}}\hline
Section & Question & Evidence & Key result & Details\\\hline
\multicolumn{5}{@{}l}{\textbf{The law and its boundary}}\\
\ref{sec:choices} & What determines the value of an instruction? & Theorem~\ref{thm:value} & The maximal jointly achievable sets, and nothing coarser & \ref{app:sufficiency}\\
\ref{sec:law} & At what rate are choices lost? & Theorem~\ref{thm:law}, 20,000 random problems & Without disturbance, each further shared command costs $2b_t$ of separation & \ref{app:law}\\
\ref{sec:boundary} & Where does one motion stop serving two requests? & 64 layouts on each of seven arms & 92.5\% served below the boundary, 2.4\% above & \ref{app:boundary}\\
\ref{sec:boundary} & What if the actuator is weaker than its model? & 256 layouts with hidden lag and backlash & 96.9\% below and 3.1\% above, once authority is measured & \ref{app:boundary}\\\hline
\multicolumn{5}{@{}l}{\textbf{The margin}}\\
\ref{sec:margin} & Why do some feasible requests fail? & Five controllers, 512 layouts on each of two arms & The sign of the margin classifies 98.9\% on Panda & \ref{app:margin}\\
\ref{sec:margin} & Why do equal optima perform differently? & Proposition~\ref{prop:margin}, its rule given to MPC on 256 layouts per arm & When targets jump, MPC gains 2.68 points on Panda and 1.74 on Fetch & \ref{app:margin}, \ref{app:pulse}\\
\ref{sec:margin} & What does reliability cost? & 13 reserves on 256 Panda layouts & Broken promises fall by 3.00 points, success by 0.53 & \ref{app:reserve}\\\hline
\multicolumn{5}{@{}l}{\textbf{The window}}\\
\ref{sec:window} & When does staying uncommitted pay? & Forecast, 30 delays, 1,024 layouts & Gain forecast to peak at a delay of 15, observed at 14 & \ref{app:forecast}\\
\ref{sec:window} & What does language limit? & Live camera and language model, 512 instructions & 318 completed against 126 for immediate pursuit & \ref{app:language}\\\hline
\multicolumn{5}{@{}l}{\textbf{The last reversible moment}}\\
\ref{sec:intro} & When is a correct answer useless? & 384 live Gemini sessions at six clocks & 0 of 64 completed in real time, 57 of 64 at $k=8$ & \ref{app:streaming}\\
\ref{sec:moment} & Is earlier action better? & Catching with and without bracket contact, 320 layouts & Turning 10~ms later gains 12.34 points, 1.48 without contact & \ref{sec:bracket_checks}\\
\ref{sec:moment} & Does earlier inference help? & 256 live GPT-6.3 Astra requests at two clocks & Starting at the request raises completion from 0 to 61 of 64 at $k=8$ & \ref{app:streaming}\\
\ref{sec:moment} & What is accuracy worth in motion? & A report against a third turning time, two falls & Break-even accuracy moves from 61.54\% to 91.30\% & \ref{sec:exchange}\\
\ref{sec:moment} & Does velocity matter? & 255 live reversal replies during motion & 209 arrive before the last reversible position, nine before the last reversible state & \ref{app:velocity}\\
\ref{sec:feedback} & When does motion change the message? & Certificate on the message laws, braking in 512 live trials & Preserving choices is certified to help when $D<G$ & \ref{app:observation}, \ref{app:braking}\\\hline
\end{tabular}
\end{table*}

\begin{table*}[t]\centering\small\setlength{\tabcolsep}{4pt}
\caption{\textbf{Part II, extensions.} Each group extends one section of the main text.}
\label{tab:further}
\begin{tabular}{@{}l>{\raggedright\arraybackslash}p{.30\textwidth}>{\raggedright\arraybackslash}p{.46\textwidth}l@{}}\hline
Extends & Question & Result & Details\\\hline
\ref{sec:choices} & When is one robot, or one stream of reports, better than another? & Physical Comparison, Posterior Sufficiency, a reversal bound of $2/9$ and a sharp price for a late forecast & \ref{app:information}\\
\ref{sec:window} & When is it worth changing the motion while waiting? & A closed-form window, and an 8.93-point gain on contact pushing at tick 42 with none at tick 38 & \ref{app:window2}\\
\ref{sec:moment} & When should a report be used? & The dispatch theorem, and the value of force measured in reports & \ref{sec:jitter}\\
\ref{sec:law} & How fast can choices be computed, and how wrong may the model be? & Maximum flow for ordered plants, computation as lost authority, and bounds under model error & \ref{app:orderflow}\\
\ref{sec:moment} & What do physical choices add to a model that listens while it speaks? & StreamingRUA keeps the final request reachable 0.78 s longer than pursuit, with an eighth of the computation of MPC & \ref{app:duplex}\\\hline
\end{tabular}
\end{table*}

\section{Theory of physical choices}
\label{app:theory}
\noindent\emph{Proofs for Sections~\ref{sec:choices}, \ref{sec:law}, \ref{sec:margin}, \ref{sec:moment} and~\ref{sec:feedback}.}\par\smallskip
\subsection{Protocol, commitment and action}
\label{app:sufficiency}
\paragraph{Objects.}
Each request specifies a terminal contract and a possible exogenous observation path, including report timing and silence. Shared prefixes require identical commands. A request is guaranteed if the policy meets its contract for every admissible disturbance along that path, and $\mathcal F_h$ is the family of sets guaranteed by a single causal policy. The value $V_h(p)$ sums the probabilities of requests guaranteed for all disturbances. The adversary may use different disturbances for different requests. To compare histories, align the identities and weights of the remaining requests. If a posterior changes, its weights must also be supplied.

\paragraph{Action sufficiency.}
Let a class $C$ of value-equivalent histories have common family $\mathcal F_C$. It admits a common optimal first command for every prior, which may depend on the prior, exactly when
\begin{equation}\eqfit{$\displaystyle \bigcap_{h\in C}U_h(S)\ne\varnothing
       \quad\text{for every maximal } S\in\mathcal F_C .$}\end{equation}
For necessity use the uniform prior on $S$. For sufficiency select any maximizing maximal set and a common witness. This is a test of the information needed at dispatch. Continuing under partial information also requires that each promise can be implemented after every subsequent observation. Repeating the condition for every feasible outstanding promise at every reached class suffices by backward induction. If arbitrary first-action menus, including singletons, must be supported, the action-indexed feasible families are themselves minimal by the same uniform-prior argument applied to each singleton menu.

\paragraph{What a controller has to store.}
For independent axes, store the live graph and, for each request, its signed lower and upper offsets from the current projected position. Supply the current authority $b_t$, post-command budget $q_t$, posterior weights and outstanding requests. For a compatible $S$, the admissible normalized commands are
\begin{equation}\eqfit{$\displaystyle U_h(S)=\{u\in[-1,1]^d:\ |y_t+b_t\odot u-z_i|\le h_i+q_t,\ i\in S\}.$}\end{equation}
Graph selection and center projection therefore give $V_h(p)=\widetilde V(\Phi(h),p)$ and an optimal dispatch $\widetilde\pi(\Phi(h),p)$ from this statistic $\Phi$, recomputed from measurements and a dynamics adapter. If identical public measurements conceal states requiring incompatible commands, one common input must serve the entire possible-state set.

\subsection{Proof of the separation law}
\label{app:law}
\paragraph{Information pattern.}
The bounds $b_t,e_t\ge0$ are known. The disturbance may follow the command, is observed through the next state and carries no identifying information. Reports precede control and their partitions refine. All tests apply coordinatewise.

\begin{proof}[Proof of Theorem~\ref{thm:law}]
At any public node retain only the selected descendants $S'\subseteq S$ consistent with it. Empty branches impose no constraints. Just before the disturbance, the commanded position must lie in
\begin{equation}\eqfit{$\displaystyle W_t(S')=\left[\max_{i\in S'}(z_i-h_i)-q_t,\
                   \min_{i\in S'}(z_i+h_i)+q_t\right].$}\end{equation}
At the last tick this is the terminal intersection eroded by $e_t$. At earlier ticks, intersect the viability intervals of all children and erode by $e_t$. In both cases, expanding the resulting nonempty interval by $b_t$ gives the pre-command interval with $R_t$ replacing $q_t$, which closes the induction. If the interval is empty at any later node, $S$ cannot be guaranteed. Nonemptiness of every $W_t$ is exactly the pair test over shared commands, including pairs $i=j$. Membership of the initial position is exactly the individual test. Projecting the center of $W_t$ onto $[y_t-b_t,y_t+b_t]$ gives a legal witness at every reached node. Products over axes are legal under the stated independence.
\end{proof}

The backward erosion is standard robust control geometry~\citep{Blanchini1999}. The refinement structure reduces the subtree tests to one number per pair and axis. A maximum-weight independent set, after removing individual and diagonal failures, maximizes guaranteed mass.

\paragraph{Which shared command binds.}
Since $q_t-q_{t+1}=b_{t+1}-e_t$, only the last common command matters when this difference is nonnegative throughout. Otherwise an earlier disturbance can bind despite ample total authority, as in the example $b=(5,1)$, $e=(3,0)$. There the net authority is $R_0=3$, yet the first disturbance can push the arm by three and the last command can correct only one.

\paragraph{Streaming updates and cost.}
With nonincreasing $q$, two requests that survive in the same history keep the same last shared tick, so their edge survives unchanged and only the individual test depends on the measured position. A changed target requires testing only its incident edges. For general $q$, rebuild the suffix minima as the clock advances. The guarantee applies when the selected requests are retained on their branches. Reoptimizing freely after a disturbance may replace a promise by another of greater mass.

For $n$ requests, $d$ axes and $T$ ticks, public history comparisons take $O(n^2T)$, prefix minima $O(Td)$ and pair tests $O(n^2d)$. With unlimited memoization and component sizes $c_j$, at most $\sum_j2^{c_j}$ component masks require solving.

\paragraph{Sensing uncertainty.}
If a terminal center is known only within a fixed radius $\eta_i$ and never refined, erode $h_i$ by $\eta_i$, rejecting negative radii. The intersection over possible centers proves exactness for this information pattern.

\paragraph{Exact comparison.}
The independent integer comparison draws 20,000 cases from seed 20261221. Use 1--6 ticks, 1--7 scenarios, uniform integer command radii in $[0,9]$, disturbance radii in $[0,7]$, centers in $[-15,15]$ and tolerances in $[0,12]$. Recursively partition each group at the next observation. Compare feasibility of the full collection by interval recursion and pair minima. In 14,330 cases some disturbance exceeded contemporaneous authority. Every test uses exact integer arithmetic. The online floating-point implementation declares conflict for violation greater than $10^{-12}$ in position units. The full law agreed with the recursion on every case. A law that checks only the last shared command misjudged 546 of them.

\subsection{Margin and broken promises}
\label{app:margin}
\begin{proof}[Proof of Proposition~\ref{prop:margin}]
After the current command the pair conflicts among the remaining requests are unchanged, so only individual reach from the new position matters. A displacement of radius $\rho$ preserves $S$ exactly when the post-command position is at distance at least $\rho$ from every face of $W$. On axis $k$ a position $x_k$ has distance $\frac12\mathrm{width}(W_k)-|x_k-\mathrm{mid}(W_k)|$ to the nearest face, which projecting the center onto $A_k$ maximizes. The axes are separate, so one command attains all maxima together. The edge of $A$ ceases to constrain the robot after dispatch.
\end{proof}
Robust MPC also studies bounded disturbances~\citep{Mayne2005}.

\paragraph{Margin at the report.}
For a request $i$ and measured projected position $y_t$ at the tick $t$ when its identity becomes public, the margin is $\min_k\{h_i+R_t-|y_t-z_i|\}_k$ with $e=0$. We computed it from the stored trajectories of 512 Panda and 512 Fetch layouts under StreamingRUA, rolling MPC, mean pursuit, centering and waiting, 14,195 request branches per arm. On Panda the sign classified 98.9\% of outcomes. Success was 23 of 2,112 for negative margins, 86.1\% of 834 between 0 and 0.2 steps and 99.8\% of 11,249 beyond. On Fetch it was 0.3\%, 99.8\% and 100\%. Among the StreamingRUA and MPC branches on Panda, a logistic model on controller identity alone had log likelihood $-1559$, on margin alone $-232$ and on both $-212$. Controller identity therefore keeps a small contribution once margin is known. It is concentrated between 0 and 0.2 steps, where success was 93.0\% for StreamingRUA, 80.8\% for MPC, 93.4\% for mean pursuit, 95.3\% for centering and 73.5\% for waiting. Reweighting the MPC branches to the margin distribution of StreamingRUA moved unweighted branch success from 90.84\% to 92.42\%, against 93.41\% for StreamingRUA, which removes about three fifths of the gap.

\paragraph{A bound on broken promises.}
Let $P$ indicate that the realized request belongs to the initial promise and $Y$ that it is completed. If the observed residuals stay within the assumed bounds on an event $E$ and the command and disclosure assumptions hold there, then $P\cap E\subseteq Y$ when promises are retained. Hence $\Pr(P\cap Y^c)\le\Pr(E^c)$, and for coverage $c>0$ the conditional rate of broken promises is at most $\Pr(E^c)/c$. A union bound on valid per-step tail probabilities certifies $E$, without independence.

\paragraph{Reduced models.}
Suppose a reduced model supplies a nonempty inner family $F^-$ with executable witnesses and an outer family $F^+\supseteq F^-$ containing all feasible sets, and put $V^\pm(p)=\max_{S\in F^\pm}p(S)$. The gap $V^+(p)-V^-(p)$ bounds the optimality loss. Its worst value over priors is
\begin{equation}\eqfit{$\displaystyle \max_{S\in F^+,\ S\ne\varnothing}
 \left(1-\max_{\lambda\in\Delta(F^-)}
        \min_{i\in S}\Pr_{A\sim\lambda}(i\in A)\right),$}\end{equation}
with zero for an empty maximum. For fixed $S$, mass outside $S$ cannot increase $p(S)-V^-(p)$ above the best prior supported on $S$. Exchange the minimizing prior on $S$ and the maximizing mixture over inner sets by finite minimax. This yields the formula. Optimal execution for known weights uses a deterministic witness.

\subsection{Proof of the last reversible moment}
\label{app:moment}
At an exogenous tick $\tau$ the controller learns $i$ without error and may first act on it. The plant is deterministic. Take $\tau=T$ to include an answer too late for any command or one that never comes. For a legal silent path $x$ define the feasible switch ticks
\begin{equation}\eqfit{$\displaystyle \mathcal R_i(x)=\{t\le T:\ x_{0:t}\text{ admits a legal completion for }i\},$}\end{equation}
where the state includes earlier violations. Let $L_i(x)=\max\mathcal R_i(x)$, or $-1$ with $F_i(-1)=0$ for the empty set. Copying a late switch after an earlier report shows that $\mathcal R_i(x)$ is an initial interval. The remaining argument is in the main text. If no maximum is attained, the same argument gives a supremum.

This is again a question about joint choices. Index requests by $(i,t)$ with masses $p_i\Pr(\tau=t\mid i)$. Two of them must share motion while both remain silent, and each maximal set is encoded by the last retained tick of each request. Extending request $i$ from tick $a$ to $b>a$ earns $p_i\Pr(a<\tau\le b\mid i)$. With a restricted menu of corrections, sum only over successful ticks, which may have gaps.

\subsection{Messages that depend on motion}
\label{app:observation}
Let $z$ record the complete observable message with its arrival tick, including a silence symbol at $T$. Assume finite alphabets, deterministic known motion independent of the hidden request, disjoint terminal goals and no information after the message. Conditioned on $z$, all requests with positive likelihood induce the same controller history, so one completion collects the mass of at most one feasible request. Selecting a maximizer and executing its witness attains each summand of $V(x;K_x)$. Randomizing the prefix cannot improve on the best deterministic choice. With perfect identification and exogenous timing this recovers Theorem~\ref{thm:moment}. With overlapping goals, replace the maximum over single requests by the largest weight of a jointly achievable subset.

\paragraph{Certificate.}
With $G$ and $D$ as in Section~\ref{sec:feedback},
\begin{equation}\eqfit{$\displaystyle G-D\le V(y;K_y)-V(x;K_x)\le G+D.$}\end{equation}
Fix any decoder and its feasible completions on $y$. For each request the successful messages form an event whose probability changes by at most the corresponding total variation. Average over requests, then apply the argument to the optimizer under each law.

\subsection{Implementation}
\label{app:implementation}
The following implementation retains the selected set through subsequent compatible messages in the guaranteed version. The rolling version instead updates the objective as messages change.
\begin{quote}\setlength{\emergencystretch}{2em}\interlinepenalty=10000\small
\textbf{At each command permission}\\
1. Update the projected state from the public measurement and executed inputs. Restrict to the observed history. Amend changed targets and invalidate stale graph solutions.\\
2. Remove requests that fail the reach test or the pair test with $i=j$. Keep the promise, restricted to this branch, while it is feasible. Otherwise solve for maximum remaining mass.\\
3. Take all isolated vertices. Sum optima over disconnected components. In each connected component compare excluding a vertex with including it and excluding its neighbors. Memoize by subset.\\
4. Project the center of $W_t(S)$ onto the reachable box. On an empty selection track the conditional mean. Check the next observation before revising.
\end{quote}

\section{Where one motion stops serving two requests}
\label{app:boundary}
\noindent\emph{Evidence for Section~\ref{sec:boundary}. The separation law tested on seven arms and on an actuator weaker than its model.}\par\smallskip
\paragraph{Design.}
For remaining commands $r\in\{1,2,3,4\}$ and shared commands $\tau\in\{2,4,6\}$ we place two requests at $c\pm sn/2$, where $n$ is a random direction with largest component one and $c$ is uniform within half a step of the start on each axis. The tolerance is $h=0.55$ steps per axis. A step is 32~mm on Fetch and 10~mm elsewhere. The load of a pair is
\begin{equation}\eqfit{$\displaystyle \ell=\max_k\frac{|z_1-z_2|_k-2h}{2Q_k(r)},\qquad Q_k(r)=\sum_{j=1}^{r}K_{j,kk},$}\end{equation}
and takes the values $0.55,0.65,\dots,1.45$. Theorem~\ref{thm:law} places the boundary at $\ell=1$. Before the report the controller aims at the midpoint, afterward at the named request, in both cases with the pulse projection of Section~\ref{sec:boundary}. A pair is served when both branches end within tolerance. As a control, each request is also attempted with its identity known from the first command, and the primary analysis keeps pairs whose two requests both succeed in this control. The seven probes use separate starts. Fetch, Meta-World and Panda reuse the probes of the earlier experiments.

\paragraph{Results.}
A separate pilot of 24 layouts on Panda and Fetch led to two design choices: conditioning on individually achievable pairs, because Fetch leaves its workspace at high load, and a smaller displaced motion in the capacity measurement. The experiment then used 64 new layouts per arm. Table~\ref{tab:boundary} gives the results for every arm. Averaged over the seven arms, both requests succeed in 92.5\% $[91.3,93.7]$ of cases below the boundary and 2.4\% $[1.8,3.1]$ above it. Once the load exceeds the boundary by 15\%, the midpoint motion serves both requests in 0.8\% of cases.

\begin{table*}[t]\centering\small\setlength{\tabcolsep}{4pt}
\caption{The boundary on each arm. Joint success in percent among individually achievable pairs, with 95\% intervals from resampling 64 layouts. Critical separation is the midpoint between the last served separation and the first failure, averaged over layouts and shared commands, against the law in parentheses. MAE is the mean absolute error of the predicted critical separation in steps. $D/2Q$ is the measured over the fitted authority, 5th to 95th percentile.}
\label{tab:boundary}
\fits{\begin{tabular}{lrrrrrrrrrr}\hline
&&\multicolumn{2}{c}{Joint success}&\multicolumn{4}{c}{Critical separation, mm (law)}&\multicolumn{2}{c}{MAE, steps}&\\
Arm & Alone & Below & Above & $r=1$ & $r=2$ & $r=3$ & $r=4$ & Law & Counting & $D/2Q$\\\hline
Fetch & 90.2 & 99.9 [99.8, 100.0] & 0.0 [0.0, 0.0] & 96.3 (96.3) & 162.8 (162.8) & 228.6 (228.6) & 293.6 (294.5) & 0.003 & 0.06 & 0.94--1.00\\
Meta-World Sawyer & 100.0 & 89.9 [85.8, 93.6] & 9.8 [5.8, 14.5] & 12.9 (12.9) & 18.2 (18.2) & 27.1 (27.1) & 39.1 (39.1) & 0.096 & 3.73 & 0.60--1.43\\
Panda & 99.9 & 89.2 [85.3, 92.7] & 0.2 [0.0, 0.5] & 21.1 (21.6) & 39.3 (40.8) & 60.0 (62.2) & 82.4 (84.8) & 0.181 & 1.03 & 0.84--1.11\\
UR5e & 99.8 & 91.5 [88.7, 94.2] & 5.1 [3.2, 7.2] & 21.4 (21.6) & 39.7 (40.1) & 59.7 (60.4) & 80.2 (81.7) & 0.285 & 1.10 & 0.79--1.25\\
IIWA & 99.9 & 97.5 [96.0, 98.9] & 0.4 [0.0, 1.1] & 21.5 (21.6) & 39.4 (39.7) & 58.8 (59.5) & 79.3 (80.2) & 0.066 & 1.25 & 0.92--1.08\\
Kinova3 & 99.3 & 90.0 [86.4, 93.2] & 0.0 [0.0, 0.0] & 19.7 (20.6) & 36.1 (37.6) & 55.6 (56.3) & 74.2 (75.8) & 0.090 & 1.46 & 0.92--1.09\\
Jaco & 99.1 & 89.5 [85.5, 93.3] & 1.3 [0.6, 2.0] & 20.0 (20.4) & 36.3 (37.6) & 55.8 (56.4) & 76.1 (76.3) & 0.132 & 1.40 & 0.80--1.11\\
\hline
\end{tabular}}
\end{table*}

\paragraph{Critical separation.}
The grid resolves the critical separation to about 5\% of the load. Cells in which a request fails on its own before the pair does, or in which no transition occurs inside the grid, are censored. They make up at most 9.4\% of cells on any arm. Changing $\tau$ from 2 to 6 at fixed $r$ moves the critical separation by 0.000 to 0.016 steps on average. Counting commands replaces $Q_k(r)$ by $r$ along the dominant axis.

\paragraph{Direct measurement of authority.}
After the same shared motion we apply $r$ full commands along $\pm\mathrm{sign}(n)$ and measure the separation $D_k$ of the two endpoints. The law equates $D_k$ with $2Q_k(r)$. Repeating this after a shared motion displaced by 1.5 steps toward one request leaves the medians unchanged within 0.02, as the law requires. The spread across directions is widest in Meta-World and on UR5e, the two arms whose boundary is softest. There, the relative departure of a layout from the law correlates with its measured excess authority (Spearman 0.74 and 0.78), and cases with more than 2\% excess produce 77\% and 97\% of the successes above the boundary. Replacing fitted by measured authority raises the mean error of the critical separation on every arm, from 0.003--0.285 to 0.052--0.383 steps, and with it average success is 93.1\% below the boundary and 4.5\% above. On Panda, Kinova3 and Jaco the correlation is weak ($-0.12$ to 0.22).

\paragraph{An actuator that is weaker than believed.}
The same test on the hysteretic actuator of Appendix~\ref{app:forecast} uses 256 layouts, $r\in\{4,8,12,16\}$ of 36 commands and the public gains only. At load 0.95, success is 2\%, 16\%, 32\% and 47\% for the four values of $r$, and at 1.05 it is at most 2.3\%. The measured authority has median 0.79, 0.89, 0.93 and 0.94 of the public value. Slack and lag consume a nearly fixed amount, which weighs most when few commands remain. With measured authority in the load, 96.9\% of pairs below one and 3.1\% above one are served.

\section{The margin inside a choice}
\label{app:pulse}
\noindent\emph{Evidence for Section~\ref{sec:margin}. How authority is measured, and what the choice between equal optima is worth.}\par\smallskip
\paragraph{Calibration and controller.}
For each simulated arm we sampled four independent starts (190000--190003). From each start we executed a zero trace and six traces with one signed unit command followed by eleven zero commands. We took half the positive-minus-negative response at each elapsed tick and averaged over starts. The zero response supplies the drift $d_t$. Under superposition the measured state is $x_t=x_0+d_t+\sum_{s<t} K_{t-s}u_s$. Substituting this expression into the main-text projection and adding $d_T-d_t$ cancels elapsed effects exactly. We use the measured current $x_t$, including deviations, and treat the subsequent impulse tails as invariant. The projected feedback command aims at $y^*_{t+1}$ by dividing $y^*_{t+1}-y_t$ coordinatewise by the diagonal of $K_{T-t}$ and clipping to the command range. At identity, all pulse-corrected methods use the disclosed point as $y^*$.

\paragraph{Fixture experiment.}
Each of 512 layouts has four to seven candidate offsets along a uniformly oriented horizontal fixture. Half of the candidates lie far from the start and half near it. The far half, rounded down, have longitudinal offsets uniform from 2 to 4.2 steps, the rest from .35 to .95. Lateral offsets are uniform within .8 steps. Heights have a shared offset uniform from $-1.5$ to 2.5 and Gaussian noise of standard deviation .55. Clip horizontal coordinates to $[-4,4]$ and vertical to $[-2,3]$. The prior normalizes independent uniform draws on $[.5,1.5]$. Even seeds receive a coarse binary partition at tick 2 or 3. Odd seeds have no such message. Identity arrives at tick $4+(\lfloor s/2\rfloor\bmod4)$ for layout seed $s$. Each arm uses the same normalized requests and eight commands. One command lasts 40~ms on Fetch and 50~ms on Panda. We execute all candidate branches and check common commands up to each report. Success requires terminal error at most .55 on every normalized axis.

\paragraph{Matched optimization.}
For each nonempty subset, rolling MPC propagates viable endpoint boxes backwards through the public tree, expands by the current actuator bounds and intersects across future observed children. At the current node it intersects the resulting allowable successor set with the reachable box and takes the midpoint for a maximum-mass feasible subset. It applies only the first action before re-solving. All 1,024 paired nominal values agreed within $10^{-9}$. Recomputing the graph at every command reproduced the exhaustive solver's commands to $10^{-8}$. Given a unique best subset, averaging the lower and upper feasible envelopes at the first step gives the midpoint of the same first-step intersection. The two planners therefore issue the same first command.

\begin{table}[ht]
\centering\small\setlength{\tabcolsep}{2.7pt}
\caption{Fixture results on 512 layouts per arm. Values are percentages. Decision cost in milliseconds sums all eight timed commands, averages over candidate priors and then layouts. Timings include the selector when invoked.}
\fits{\begin{tabular}{lrrrr}\hline
&Fetch&Panda&Fetch ms&Panda ms\\\hline
StreamingRUA, counting commands&97.27&65.86&.32&.40\\
StreamingRUA, response for later commands only&97.27&79.22&.38&.49\\
Mean pursuit&95.93&87.67&.17&.28\\
Centering&95.58&86.58&.18&.32\\
StreamingRUA&97.93&93.92&.38&.52\\
Rolling MPC&97.90&91.18&2.38&2.79\\
Recomputed graph&97.90&91.18&1.04&1.48\\
Conditional mean fallback&97.93&93.86&.32&.46\\
First command idle&97.93&93.93&.37&.50\\
Waiting&74.61&63.92&.13&.24\\\hline
\end{tabular}}
\end{table}

The conditional fallback uses the mean only when there is no intermediate branch and the mean is reachable before identity while preserving every target in the nominal model. It called the planner on 59.18\% of Fetch and 64.84\% of Panda layouts. The 99th percentiles of StreamingRUA command time were .27 and .29 ms, compared with 1.34 and 1.49 ms for rolling MPC. Both methods met every clock period. A one-tick hold did not measurably lower the StreamingRUA score.

The four unweighted cells (StreamingRUA only, MPC only, both, neither) are $(77,4,2575,183)$ for Panda and $(1,0,2776,62)$ for Fetch. We resampled 512 layouts with replacement 10,000 times for each paired contrast, keeping all branches together. The same procedure gives the intervals for relative reductions in failure, one minus the ratio of the two failure rates. On the 81 discordant Panda branches, average minimum predicted clearance at disclosure was .327 for StreamingRUA and .071 for MPC. Position tracking errors averaged .114 and .057 respectively.

\paragraph{Paired rule substitution.}
The 256 further layouts use the same fixture generator with fresh robot starts. StreamingRUA supplies its originally selected set restricted to the current message. MPC supplies its recomputed maximizing subset. When the projected-center rule remains feasible we substitute that command for the original one. Empty or infeasible sets keep the original action. A second execution shifts the reference targets at identity by an independent random sign on each axis times .25. All arms and controllers share the signs on a layout.

\begin{table}[ht]\centering\small
\caption{Fresh paired success rates in percent. Each pair of columns gives unchanged and translated reference results.}
\fits{\begin{tabular}{lrrrr}\hline
&\multicolumn{2}{c}{Fetch}&\multicolumn{2}{c}{Panda}\\
&Original&Shift&Original&Shift\\\hline
Mean pursuit&96.13&94.38&87.58&86.32\\
Centering&93.92&94.37&85.34&84.75\\
StreamingRUA&97.36&95.14&93.79&90.40\\
StreamingRUA with margin&97.36&95.14&93.79&90.34\\
Rolling MPC&97.36&93.40&92.35&87.66\\
Rolling MPC with margin&97.36&95.14&93.79&90.34\\
Rolling MPC, margin on last pending action only&97.44&94.96&92.62&89.16\\\hline
\end{tabular}}
\end{table}
On Panda the rule raised MPC by 1.44 points $[.70,2.18]$ without translation and 2.68 $[1.56,3.81]$ with it. On Fetch the latter gain was 1.74 $[.93,2.56]$. Switching both original policies to identical mean feedback from tick two gave the same aggregate performance (96.13\% Fetch, 87.47\% Panda). The difference between the planners therefore arises after the first command.

\paragraph{Meta-World transfer.}
With the measured response, mean pursuit completed 57.24\%, MPC 68.56\%, StreamingRUA with a fixed construction 76.38\% and its incremental version 76.35\%, which gained 7.79 points over MPC $[6.55,9.03]$ and cut its failures by 25\% $[21,28]$. A reserve of $0.17b_t$ reduced broken promises from 3.14\% to 0.07\% and success to 74.88\%. Without it the incremental version completed 5.48\%. All methods use identical feedback after disclosure. On these 512 layouts one nominal step is one centimeter, and authority is measured by the same four-start pulse procedure.

\paragraph{Forecasting a changed servo.}
We measured new impulses before executing an additional 96 layouts per Panda variant. We first predicted scores by causal superposition of the full measured matrices under each policy, leaving the controller's future action bounds diagonal. Control gain, damping, period and queue delay were changed individually. Commands held for 100 ms double the physical duration at the same eight-command budget. The latency variant delays each action by one tick, with zero initial action. Its final command has zero authority. Each variant uses its own pulse calibration.

\begin{table}[ht]\centering\small
\caption{StreamingRUA minus rolling MPC in points. Under each condition we give the forecast and the observed difference with a pointwise 95\% half-width.}
\fits{\begin{tabular}{lrrrr}\hline
&\multicolumn{2}{c}{Original}&\multicolumn{2}{c}{Shift}\\
Variant&Forecast&Observed&Forecast&Observed\\\hline
Gain 90&3.06&$2.18\pm2.05$&5.59&$5.10\pm2.82$\\
Damping ratio .65&.59&$.77\pm.87$&1.01&$1.00\pm1.14$\\
10 Hz&0&0&$-.26$&$.10\pm1.05$\\
One-command queue&2.23&$3.95\pm1.93$&6.36&$5.59\pm2.45$\\\hline
\end{tabular}}
\end{table}
The predicted advantage was small at 10 Hz and under reduced damping. The forecast understated the unshifted queue effect. Retaining the old 20 Hz calibration at 10 Hz lowered the StreamingRUA score from 100\% to 46.05\%.

\paragraph{Enumerating every nominal tie in a bounded alphabet.}
To see how much the choice among equal optima can matter, we executed every nominal optimum of a small problem. From one start we enumerated all $3^4=81$ four-command prefixes on one Cartesian axis with alphabet $\{-1,0,1\}$. For terminal tick 5 or 6, let $B_0$ and $R$ denote the sum of the first four and remaining measured terminal impulse coefficients, respectively. At tick four the report resolves one of two equiprobable targets centered at the drift plus or minus $R+.55+.25 B_0$. Pulse feedback uses the remaining commands. We executed every nominal maximizer on the robot simulators for both targets and with shifts $0,\pm .10 B_0$ of the reference after the prefix. All maximizers had nominal value .5. At the two horizons Panda retained 38 and 44 prefixes, Fetch 42 and 46, giving 1,020 rollouts. Across tied prefixes mean unshifted success was .474 and .489 for Panda, .500 and .413 for Fetch. The best reached .5 throughout. The worst reached zero except on five-tick Fetch where every tie scored .5. Success is graded on the first axis.

\subsection{What nominal authority predicts}
\label{app:inspections}
An independent generator supplied four to seven candidate inspection points, some moving at known constant velocities. A message at tick two or three identifies a group, and exact identity arrives at tick four through seven. With the group message, every pair fits the nominal box model. Suppressing only that message creates a controlled conflict. Each command is one nominal step per axis at most, and the controller here uses these nominal steps without the measured response. This version of StreamingRUA computes the full contingent nominal plan at the start of each run and tracks its next waypoint. The gripper must finish within 0.55 nominal command steps on every axis after eight commands. A scenario MPC optimizes a command tree at each tick and minimizes expected squared terminal box miss with an energy penalty.

\paragraph{Recoveries and sacrifices.}
Over 1,024 Fetch layouts with the group message, StreamingRUA, MPC and mean pursuit all scored 100\%. Without it, StreamingRUA reached 89.93\% versus 82.61\% for mean pursuit and 81.08\% for MPC. Paired gains were 7.32 points $[6.39,8.26]$ and 8.85 $[7.76,9.95]$. Against mean pursuit it recovered 482 individual branches and lost 71. Of 475 predicted recoveries, 439 occurred. These counts weight each branch equally, while success rates use its prior. StreamingRUA spent 0.42 ms on decisions per episode compared with 6.73 ms for MPC.

We also replayed prefixes with identity revealed at every earlier tick on 128 layouts. The predicted first failure of the shared suffix agreed with the observed first failure or joint censoring on 692 of 704 branches for mean pursuit and 690 for StreamingRUA.

\paragraph{Why nominal authority fails on Panda.}
On 128 layouts without the group message, the Panda achieved 63.86\% against 63.56\% for mean pursuit and 60.46\% for MPC. Neither paired difference excluded zero. With the group message, StreamingRUA lost 5.45 points to mean pursuit. The Panda moved only about half a nominal step on its first saturated command. The mean maximum single-step discrepancy under StreamingRUA without the group report was 0.56 normalized units versus 0.07 on Fetch. This error alone is comparable to the terminal tolerance. A nominal promise that counts on a full final step then exceeds what the actuators can deliver.

\section{What a reserve buys}
\label{app:reserve}
\noindent\emph{Evidence for Section~\ref{sec:margin}. Coverage exchanged for reliability on moving fixtures.}\par\smallskip
We ask how much reliability a reserve buys and what it costs. On Panda we translate the fixture by independently signed 0.17 steps per axis after each command, keep the initial promise on every feasible branch and compare 13 assumed bounds on exactly the same fixture motions. We also compare the requests promised under both policies. At 0.17 these account for 88.21\% of the mass, and execution on them improved by 2.06 points of total mass $[1.17,3.09]$. Overall the reserve rescued 2.88 points and harmed 3.41. The reserve lowers broken promises by 3.00 points $[1.85,4.28]$ at a cost of 0.53 points of success, which gives the exchange rate of 0.18 quoted in Section~\ref{sec:margin}. Resampling layouts gives a 95\% interval of $[-0.13,0.70]$, where negative values mean that the reserve costs nothing. Mean planning cost per episode was 0.83 ms under both settings.

\begin{table}[ht]\centering\small
\caption{Reserves on 256 Panda layouts. Count is mean requests promised per layout, cover the mass promised and $e$ the assumed error. Fulfillment conditions on a promise. Broken and unpromised success use all request mass. All are percentages except $e$, count and controller milliseconds per eight commands. Figure~\ref{fig:window}C plots the reserves that make a promise.}
\label{tab:reserve}
\fits{\begin{tabular}{rrrrrrrr}
\hline
$e$&Count&Cover&Fulfill&Success&Broken&Unpromised&ms\\\hline
0.00&5.24&93.30&96.49&90.06&3.28&0.04&0.83\\
0.04&5.21&92.88&96.96&90.06&2.82&0.00&0.83\\
0.08&5.15&91.96&97.88&90.18&1.95&0.17&0.84\\
0.12&5.07&90.59&98.83&90.15&1.06&0.63&0.84\\
0.15&5.00&89.51&99.46&89.76&0.48&0.74&0.84\\
0.17&4.97&89.03&99.69&89.53&0.28&0.78&0.83\\
0.19&4.95&88.50&99.69&89.08&0.28&0.86&0.83\\
0.22&4.88&87.49&99.68&88.48&0.28&1.27&0.83\\
0.25&4.78&85.72&99.76&87.27&0.20&1.75&0.84\\
0.30&4.60&82.74&99.76&85.12&0.20&2.58&0.85\\
0.36&4.34&78.65&99.74&82.57&0.20&4.12&0.84\\
0.45&3.81&70.04&100.00&80.00&0.00&9.96&0.83\\
0.55&0.00&0.00&--&85.25&0.00&85.25&1.10\\
\hline
\end{tabular}}
\end{table}

In Table~\ref{tab:reserve}, coverage cannot increase as the assumed disturbance set grows at fixed root, because every larger-budget witness is a smaller-budget witness. The zero-coverage endpoint uses a fallback and has no fulfillment rate. For utility defined as success minus $\lambda$ times broken-promise mass, the .17 rule overtakes zero when $\lambda>0.00528/0.03001\simeq0.176$.

\paragraph{Two arms.}
On 128 further layouts per robot, drawn as in Appendix~\ref{app:inspections}, the fixture moves in the same way after every action. The current offset is observed, the next one hidden. We measured both success and the probability mass promised at the root but missed at the endpoint. The incremental versions optimize anew at each tick and project the center of the continuation region. The nominal one sets $e=0$ throughout. If selection fails, they pursue the mean.

\begin{table}[ht]
\centering\small\setlength{\tabcolsep}{2.7pt}
\caption{Moving targets. Entries are percentages of all request mass. The last two columns quantify broken promises. Dash indicates no promise was logged.}
\fits{\begin{tabular}{lrrrrrr}
\hline
&\multicolumn{2}{c}{Hit}&\multicolumn{2}{c}{Promised}&\multicolumn{2}{c}{Promised and missed}\\
Controller&Fetch&Panda&Fetch&Panda&Fetch&Panda\\\hline
Most probable&86.68&80.48&--&--&--&--\\
Posterior mean&96.48&87.79&--&--&--&--\\
Rolling MPC&95.53&88.40&--&--&--&--\\
Original direct&96.39&90.87&--&--&--&--\\
Incremental, $e=0$&96.39&90.86&98.68&94.60&2.28&4.30\\
Incremental, $e=.17$&96.27&90.21&95.71&90.19&0&0.60\\\hline
\end{tabular}}
\end{table}

The robust rule made fewer promises and broke fewer. Retaining the initial promise and reselecting at each step produced the same aggregate scores here. Relative to rolling MPC on Panda, the nominal incremental controller gained 2.46 points $[0.50,4.55]$ and the robust one gained 1.82 $[-0.13,3.89]$. On Fetch the simple mean achieved the highest point estimate. The robust rule is useful when the cost of breaking an announced commitment matters.

\section{Forecasting the window on an actuator with hidden lag}
\label{app:forecast}
\noindent\emph{Evidence for Section~\ref{sec:window}. A forecast of the window on 1,024 layouts.}\par\smallskip
\paragraph{The forecast.}
Only nominal gains, candidate sites, probabilities, current position and a refining report history are public. In the initial 1,024-layout test mean pursuit, waiting and both StreamingRUA versions reached 100\%. We then predicted success on 1,024 new layouts before executing the nonlinear plant, shifting the full disclosure schedule over a 36-command horizon. The initial compatible mass forecasts the success of StreamingRUA, and a nominal simulation forecasts mean pursuit.

\paragraph{Contrasts at delay 12.}
The gain over mean pursuit was 37.6 points, over MPC 13.1, and the further gain from the reserve ($e_t=0.17b_t$) 5.0. MPC takes the same nominal subset and centers the intersection of the reachable and viable boxes, whereas StreamingRUA projects the viable center onto the reachable box. The comparison isolates the choice of command among nominal ties.

\paragraph{Where the forecast error comes from.}
Nominal success crossed one half at 16 against a forecast of 19, and the version with reserve at 17 against 18. Let $M$ be the mass promised at the start, and let $P$ and $Y$ indicate that the drawn request was promised and completed. Averages over layouts satisfy
\begin{equation}\eqfit{$\displaystyle \bar M-\bar Y=(\bar M-\bar P)+\overline{P(1-Y)}-\overline{(1-P)Y}.$}\end{equation}
The three terms are sampling error, broken promises and successes outside the promise. At delay 16 the nominal controller promised 587 sampled requests, missed 125 and solved seven others, leaving 469 successes. Sampling offset the shortfall by 1.59 points. With reserve it promised 555, missed 41 and solved none outside, leaving 514. The mass of broken promises fell by 8.20 points $[5.18,11.23]$, a post hoc simultaneous 95\% band over 30 delays from 10,000 paired layout resamples. Both forecasts use the simplified actuator, whose authority exceeds the true one (Appendix~\ref{app:boundary}). At a delay of 29 no report can affect motion, and StreamingRUA still completed 18.5\% by committing to a plausible site.

\paragraph{The actuator.}
Each of eight sites lies at a random direction times a radius in $[.42,.82]$ in three dimensions. Normalize independent weights in $[.6,1.4]$. A permuted binary refinement at ticks 7, 14 and 21 eventually reveals the site. Delay pads the initial common history. The gain per tick and axis is a uniform draw in $[.045,.075]$ times a sinusoidal modulation of amplitude .09. On reversal, a hidden slack of .08--.19 consumes input travel. The excess signed input $v$ drives a velocity filter with retained fraction .32--.58 and new drive $\tanh(1.35v)/\tanh(1.35)$. Apply a unit-diagonal mixing matrix with off-diagonals in $[-.12,.12]$, then the public diagonal gain. Observe position and current label. The filter, slack and mixing are hidden. Grade final maximum-axis error at most .08. A single independent draw from the prior is shared within each layout across methods and delays.

At delay $d$ the evaluator scores the nominal mean rollout on the common sampled scenario. The mean policy receives only its segment of the report tree. StreamingRUA forecasts sum prior mass without the sampled identity. Forecast crossing dates were 11, 19 and 18 for mean pursuit, StreamingRUA and StreamingRUA with reserve. For uncertainty we resampled 1,024 entire layout curves 10,000 times, taking the 95th percentile of the maximum absolute centered deviation over all 90 contrasts. The nominal graph is identical for rolling MPC and nominal StreamingRUA. With multiple selected requests, MPC takes the midpoint of the intersection of reachable and continuing boxes, while StreamingRUA projects the continuing center. They agree on singletons.

\section{A camera, a running clock and a late instruction}
\label{app:language}
\noindent\emph{Evidence for Section~\ref{sec:window}. A language model generates the report while the arm moves.}\par\smallskip
\begin{figure*}[t]\small
\begin{minipage}[c]{.752\textwidth}\includegraphics[width=\linewidth]{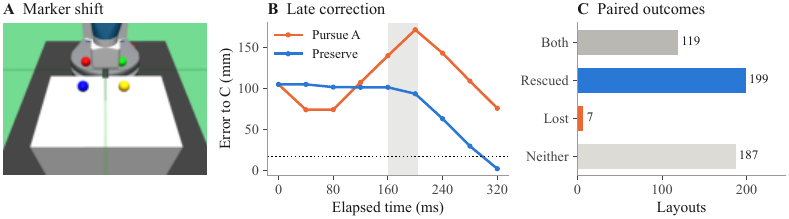}\end{minipage}\hfill
\begin{minipage}[c]{.236\textwidth}\captionsetup{font=scriptsize,skip=0pt}\caption{\textbf{Staying uncommitted saves a late correction.} A--B. The first layout by seed that StreamingRUA completes and pursuit of A does not. The fixture shifts at 160 ms. The model finishes identifying C (blue) at 204 and 205 ms in separate executions. Both robots can revise but only one reaches C by the deadline. The retrospective error uses the final marker position and the dotted line marks tolerance. C. All 512 paired outcomes.}
\end{minipage}
\end{figure*}
In FetchReach we render four colored markers and fit their centers from RGB-D. The hand can move toward provisional marker A before the fixture shifts at tick four. A text model then interprets a request naming the final marker. Perception and 40 ms command intervals continue during generation. The action changes only after a valid answer. We fixed the camera, template, controller and grade on two development panels of eight and 16 layouts. On the first, StreamingRUA completed three, waiting six and mean pursuit six. On the second, StreamingRUA completed eleven, mean pursuit nine, waiting eight and pursuit of A four. Each execution uses a fresh local model call. Instructions cycle evenly over four strings.

\paragraph{StreamingRUA against immediate revision.}
With Qwen2.5-0.5B-Instruct, both controllers interpreted 384 of 512 requests correctly. Every B was read as D. StreamingRUA completed 318 tasks versus 126 for pursuing A and immediately revising on receipt. Of these, 199 were rescues and seven were losses, a paired gain of 37.50 points $[33.01,41.99]$. Conditional on a correct answer the success rates were 82.81\% and 32.81\%. StreamingRUA spent 0.63 ms per episode versus 0.20 ms for pursuit. Median request-to-reply time was 43.72 ms for StreamingRUA and 44.15 ms for pursuit. Both completed near 321 ms of wall time.

On confirmations the counts were 121 versus 124 out of 128. On revisions they were 197 versus two out of 384. Holding those conditional rates fixed, the expected gain changes sign when revision probability exceeds $3/(3+65)=4.41\%$. On the first 128 layouts, StreamingRUA completed 86, rolling MPC 81, mean pursuit 79, waiting 60 and immediate revision 33. The paired difference against MPC was 3.91 points $[-3.13,10.94]$.

\paragraph{A promise conditional on information.}
The first available plan included the true request in 506 of 512 runs. Of 191 such requests that failed, 126 had an incorrect interpretation and 65 had a correct one. Even with correct content, visibility, timing and movement can break a nominal promise. With OLMo-2-1B and SmolLM2-1.7B, each model correctly identified only A. Each achieved 32 versus 31 successes in 128 layouts. No revised target was solved. A physical choice pays only when the reply can tell its requests apart.

\subsection{When language erases a physical choice}
\label{app:erases}
An inaccurate report changes the choice tree itself. Replace a goal $i$ by scenarios $(i,r)$ with masses $p_i P(r\mid i)$, where $r$ specifies a possible public report history. Scenarios with the same received reports must still share their motion, even if the underlying goals differ. In particular, if distinct terminal targets have disjoint tolerances and no other observation identifies the goal, then
\begin{equation}\eqfit{$\displaystyle V\ \le\ \sum_r\max_i p_i P(r\mid i).$}\end{equation}
Indeed, for each transcript the same hand position can serve at most one goal. Equality requires a common causal plan serving a maximizing goal for each transcript. Thus even an optimal text decoder leaves a physical joint-feasibility problem. Timing and invalid replies belong in the transcript if available to the policy.

In the four-string test, discarding timing, Qwen mapped A and C correctly and merged B with D. With equal goal frequencies the content-only ceiling is $3/4$. The robot achieved $318/512$ with StreamingRUA and $126/512$ under immediate revision. OLMo collapsed all four to A. SmolLM2 returned A for A and B and invalid outputs for C and D. Our controller discarded invalid replies.

\paragraph{Control the reply and its clock.}
For the first 128 Qwen layouts we replayed the StreamingRUA's actual decoded marker and first actionable tick into separate Fetch simulations. To isolate command timing we supplied exact current marker positions. With the observed report schedule, StreamingRUA completed 87, mean tracking 87, MPC 86, waiting 59, immediate revision 32 and locked pursuit 32. Replacing the letter with the correct one at the same tick raised StreamingRUA to 117. Releasing the recorded letter at tick five gave StreamingRUA 96 successes, at tick six only 32. At tick seven it gave none. The controller assumed tick five and used a mean fallback after that. The delay sweep of Appendix~\ref{app:forecast} also shows situations where continuing to commit to a likely request still has value.

\paragraph{Transfer the live model interface.}
On a separate 128-layout, four-site version of the nonlinear actuator, a Qwen2.5-1.5B model received the instruction during motion. At a 6 ms command period the median reply took about eight ticks. All four methods decoded 58 of 128 correctly. Mean and rolling MPC each completed 37, StreamingRUA 35 and StreamingRUA with reserve 39. Of the successes with reserve, 29 came from 64 earlier requests and ten from 64 later ones. Preserving more options could not replace missing distinctions.

\subsection{A fast weak model against a slow strong one}
\label{app:models}
A separate experiment asked for a marker corresponding to an English action among four assignments. It has 256 direct, 256 revised, 256 sequential and 256 exclusion instructions. All models use the same texts, greedy generation and eight-token limit. Correct counts out of 1,024 were 466 for Qwen2.5-0.5B, 635 for Qwen2.5-1.5B, 352 for OLMo-2-1B and 292 for SmolLM2-1.7B. Median completion times were 42.8, 48.1, 34.7 and 30.3 ms in the same order.

In synthetic two-axis replay, four randomly rotated and permuted buttons lie at radius .38--.52. Speed is .65 per axis, tolerance .035, and the clock 50 ms. After the measured generation or a matched 150 ms, provide the decoded marker. Supply the true button by hypothesis 300 ms later. Fit a smoothed confusion table on IDs divisible by four. Use the other 768 prompts, two layouts each. At a deadline of .8 s, StreamingRUA with the smaller Qwen reached 66.0\% versus 62.3\% for pursuit with the larger Qwen. With matched latency the corresponding values were 42.1\% and 50.5\%. The paired difference changed by 12.11 points $[8.72,15.63]$ resampling whole prompts. The advantage at native timing alone has the interval $[-0.26,7.62]$. With StreamingRUA the larger model reached 68.8\% at native timing.

\subsection{Protocol of the camera study}
\label{app:loop}
A calibrated external camera observes four colored spheres of radius 25 mm. Threshold colors, take the largest connected component, back-project metric depths and fit a known-radius sphere with a robust residual. Reject inconsistent fits and retain the last estimate on misses. A separate 60-frame sinusoidal test without hand occlusion had 240 detections out of 240, mean center error 0.945 mm, 95th percentile 1.075 mm and mean combined rendering and localization time 22.0 ms at $480\times360$.

The fixture has square half-width 68--94 mm and a random per-axis offset within 14 mm. Place its center 60 mm above the starting hand, offset by $-75$ mm along the first axis. At tick four translate uniformly within 12 mm per axis and issue a text instruction to move to one of four markers in balanced rotation. Before disclosure use a provisional A and planning prior $(.4,.2,.2,.2)$, while evaluation is balanced. Mean tracking and construction wait for all four tracks. Assume identity at tick five. The planner uses 0.50 steps of tolerance against the 0.55-step grade, giving 1.6 mm of sensing reserve. At the assumed date without an answer, fall back to the mean. After a recognized marker all methods track that marker when available.

Load frozen Qwen2.5-0.5B-Instruct in half precision, and warm up separately. Send an English request over local pipes to a resident model with greedy decoding and at most eight new tokens. Check command validity after generation. Each 40 ms interval starts with rendering and perception, then polls the reply, computes a command and dispatches at the scheduled boundary. A missed calculation uses zero. Model completion never blocks the physics loop. We measure sampled hand motion after a simulator step.

We ran 512 layouts for Qwen and the first 128 of them for secondary methods and other models. Method order is random by layout, and each episode uses a separate generation. Intervals use 10,000 paired layout resamples. In the first 128, StreamingRUA wins/losses were 54/1 against pursuit, 33/7 against waiting, 16/9 against mean and 13/8 against MPC. The latter optimizes success on the same observed geometry, with .50 tolerance and expected tick-five identity.

\paragraph{Timing breakdown.}
In the StreamingRUA runs, model first-token latency, request-to-complete reply, reply-to-dispatch and first observed hand displacement over 0.5 mm had medians 22.51, 43.72, 36.96 and 80.92 ms. The last clock starts at the first observation. Rendering and perception took a median of 21.12 ms and the command computation 0.068 ms. Two of 4,096 scheduled actions missed their pre-dispatch check. There were 13,775 fresh detections in 16,384 marker-frames. Fresh center error had median 0.91 mm, 95th percentile 1.83 mm and 99th percentile 150.17 mm. The live promise statistic uses the first valid selection before assumed disclosure.

For replay use the first 128 live StreamingRUA outputs per model, their actual first actionable tick or no command by deadline. Reset the plant for each controller and supply current exact marker geometry. All controllers receive the same decoded reply, valid or not. Replacing it by the correct marker at the same tick separates decoding errors from timing. We also forced each release at ticks four through eight, with eight representing no disclosure. The public-position live transfer instead draws four sites from the nonlinear generator, no partial label, and issues the text at step 18 or 22 by seed parity. The planned arrival is seven ticks later.

\section{Insertion while the model answers}
\label{app:streaming}
\noindent\emph{Evidence for the introduction and Section~\ref{sec:moment}. Live model replies that arrive while the arm is moving.}\par\smallskip
\paragraph{Four levels of streaming.}
How early a command may precede the answer depends on the interface. A robot-use agent can wait for a complete plan (L0), dispatch commands while the model is still generating (L1), accept corrections during motion (L2), or hold a session in which the model receives new input while it emits output (L3). At every level above L0 a command can take effect before the answer is complete. The insertions of Table~\ref{tab:clock} operate at L2, and the full-duplex sessions of Appendix~\ref{app:duplex} at L3.

\subsection{Fixture and programs}
A Panda carries a rigid 12 mm square pin into a slot with a rounded guide on lateral and axial springs and a compliant seat. Placements draw independent uniform coordinates $x\in[-.17,-.11]$, $y\in[-.24,-.17]$ m, guide stiffness 2100--2700 N/m and offset $b\in[1.3,1.8]$ mm. Guide centers $s(b+2)$ mm for $s=\pm1$ require shifts $-6s$ mm. Mirrored layouts differ in contact before the request. Within each, all controllers continue from the same state. Total fixture normal load must remain at most 50 N and non-pin contact at most 0.1 N at every step. A stable seat requires depth at least 47 mm, seat load at least 0.5 N and excursion below 0.6 mm on each tip coordinate throughout the final 150 ms. Completion requires safety and seating by 2.40 s unless stated otherwise.

The target descends from 12 mm above the mouth at 50 mm/s. Direction is disclosed at 760 ms. Direct shifts at fixed reference depth over 160 ms and descends at 58 mm/s to 49 mm. Thirty programs cover shifts, retractions, holds, withdrawal, unloading and diagonal returns. Two signed velocity governors expand the menu to 32, and two axial-only variants at late takeover expand it to 34. All track interpolated targets with the same torque servo. The governor shifts while unloading to 23 mm depth over at least 120 ms, then returns at 72 mm/s. Every 10 ms it subtracts $\operatorname{clip}((d-24)/10,0,1)(.04v_x,.16v_z)$ from the next nominal reference. Here $d$ is depth in mm and velocities are backward 10 ms differences in mm/s, positive upward for $z$. Targets stay in $[-6,6]\times[-49,12]$ mm with slew limits 50 and 110 mm/s. The axial variant zeros the lateral gain.

\subsection{Live dispatch}
We ran 384 Gemini Live Robotics ER 2 Streaming Preview sessions~\citep{GoogleStreaming,GoogleER2} on 32 insertion layouts, two signs and six clocks. One simulated second took $k$ wall seconds. At 760 simulated ms an explicit left or right request was sent. Both simulated tools were nonblocking and no plant observations returned during deliberation. Each reply drove concurrent replicas, with access at the next 10 ms tick or only at 1.22 s. All replies chose the requested side before the original tool result. Dispatch preceded the boundary 313 times, and tip displacement exceeded 0.05 mm before the boundary in 308 cases.

Table~\ref{tab:clock} gives the completion counts. Replaying the 64 sessions of each clock at a 20~ms control tick completed 0, 0, 5, 54, 64 and 64.

At $k=8$, median cue-to-takeover was 100 simulated ms, followed by torque divergence after 2 ms and median tip divergence after 33 ms. Completion can be predicted from the reply delay alone. A wall delay $w$ becomes $d=10\lceil w/(10k)\rceil$ simulated ms. In a pilot, a direct shift succeeded when it began within 150 ms of the request for positive shifts and 180 ms for negative ones. A reply held until 1.22 s takes effect at least 460 ms after the request. Ignoring this gave 204 false positives and two false negatives. Replacing $d$ by $\max(d,460)$ raised pooled balanced accuracy from 81.83\% to 98.78\%, a paired 16.96 points [16.55,17.45]. A single gated 180 ms cutoff reached 98.87\%. At $k=8$, 57/64 versus zero gave 89.06 points [81.25,95.31], with both mirrors passing on 25/32 versus zero layouts.

Governor replay completed 64/64 at the next tick and 25/64 at the boundary. Holding the target from 1.04 s while waiting raised the latter to 64/64 without changing the former. Holding followed by a direct boundary shift still scored zero. Let $Y(t)$ be completion when the reply takes control $t$ ticks after the request, let inference last $d$ ticks, and let the boundary lie $b$ ticks after the request. Launch $N$ starts inference at the request and acts at the next tick, $P$ starts at the request but acts only from the boundary, and $S$ starts inference at the boundary. Under a common waiting policy
\begin{equation}\eqfit{$\displaystyle (Y_N,Y_P,Y_S)=(Y(d),Y(\max\{d,b\}),Y(b+d)).$}\end{equation}
Adjacent dispatch savings are $(b-d)_+$ and $\min(b,d)$. For a window $Y(t)=\mathbf1\{t<w\}$, $N$ beats $P$ for $d<w\le b$, and $P$ beats $S$ for $\max(d,b)<w\le b+d$. A guarded replay shifting workloads by 460 ms missed its prediction at $k=8$: $P$ beat the surrogate late launch by 6/64, or 9.38 points [3.13,17.19]. Removing velocity offsets left zero boundary successes even with early launch.

\subsection{Randomized text launch}
We ran 256 asynchronous single-turn GPT-6.3 Astra requests at high reasoning effort. Each of 32 new layouts, two mirrors and two clocks contributed an adjacent randomized pair. Text available at 760 ms was sent immediately or buffered until 1.22 s. $N,P$ shared the early reply and $S$ used a separately sampled late reply. Plants held from 1.04 s if waiting and used the governor with a 2.40 s deadline. All terminal answers chose the requested side, as did a grammar covering eight templates. Every command was applied, all histories were safe and failures missed stable seating.
\begin{table}[ht]\centering\small
\caption{Completed insertions by launch and clock. $N$ and $P$ start inference at the request and act at once or from 1.22 s. $S$ starts inference at 1.22 s, and $R$ replays it with the duration of the early reply.}
\fits{\begin{tabular}{lrrrr}\hline
Clock & $N$ & $P$ & $S$ & Replay $R$ \\\hline
8 &61/64&61/64&0/64&0/64\\
32 &64/64&64/64&52/64&57/64\\\hline
\end{tabular}}
\end{table}
At $k=8$ the launch gain $P-S$ was 95.31 points [89.06,100], randomization $p<0.00002$. At $k=32$ it was 18.75 [10.94,28.12]. The gain fell by 76.56 [65.62,85.94] points. Earlier access advanced dispatch in 47/64 and 64/64 pairs without changing any grade. At $k=8$ median early and late service durations were 3.01 and 2.91 wall seconds. At $k=32$ replaying the early duration changed nine gains and four losses, reducing estimated launch gain to 10.94 [4.69,18.75]. Refining the first four layouts from 2 to 1 and 0.5 ms changed no grade.

\subsection{A correct final pose can hide an irreversible failure}
\label{app:changes}
For insertion, let $B$ be the fraction in breach at handoff, $D$ direct completion and $G$ completion of a legal alternative. Recovery above direct control lies between $\max(0,G-D)$ and $1-B-D$. At clock ratios one and two direct control scored zero. At real time 63/64 had breached the force limit, whereas at two a governor recovered 56/64 in replay. In a separate pressure test all 142 of 256 trials that had exceeded the force limit by 1.40 s eventually seated. Holding preserved all histories and completed 255/256.

\section{Turning, braking and the last reversible moment}
\label{app:revising}
\noindent\emph{Evidence for Sections~\ref{sec:moment} and~\ref{sec:feedback}. A cup moves toward one of two scanners beneath four falling parcels.}\par\smallskip
\subsection{Turning 10 ms later, with and without contact}
\label{sec:bracket_checks}
Appendix~\ref{app:liverevise} describes the scanners, parcels and disclosure times. Completion rose from 911/2,560 (35.59\%) to 1,227/2,560 (47.93\%). The later turn helped on 239 layouts, hurt on 11 and tied on 70. In the exploratory sweep on 32 placements, completion was 25\% two ticks before and two ticks after pursuit exclusion. Changing the switch from 80 to 90 ms raised completion from 33.98\% to 48.05\% and the number of starts with both catches from 23 to 60.

On the 320 test layouts, disabling bracket contact reduced the 12.34-point advantage to 1.48 points, a paired interaction of 10.86 $[9.65,12.07]$. Of 640 starts, both active members succeeded on 272 at 80 ms and 587 at 90 ms, with 346 new double successes and 31 losses. Disabling bracket contact recovered 312 of 316 affected outcomes at 80 ms and all 34 at 90 ms.

At 0.25 ms resolution the intact gain, contact-disabled gain and paired interaction were 12.46 [11.25,13.63], 1.52 [0.78,2.27] and 10.94 [9.73,12.15] percentage points.

For each candidate active member, project the other parcel along its free-flight trajectory and measure the distance from its center to the moving bracket box under the nominal command. Subtracting the 17 mm parcel radius and minimizing over time gives signed clearance. Nonpositive clearance predicts contact. The reference trajectory and public layout are available before observing member identity. Across two switch times there were $320\times2$ starts, two active members per start and two times, giving 2,560 contact predictions. At 1 ms the predictions gave 350 true positives, 2,210 true negatives and no errors. The first member accounted for every positive.

For each transfer time the rule took the smaller clearance across the two active candidates. It chose 90 ms only if the 80 ms minimum was nonpositive and waiting strictly improved the minimum. It waited on 316 of 640 starts. Completion was 47.19\% [46.56,48.24], gaining 11.60 points [10.59,12.22] over fixed 80 ms and trailing fixed 90 ms by 0.74 points. Even without predicted contact, 53 active branches failed at 80 ms and 19 at 90 ms. When both choices were clear the default of 80 ms lost 50 catches and gained none relative to 90 ms. Against the timer the interval was [$-1.52,0.04$] points at 1 ms and the difference became $-0.90$ [$-1.68,-0.12$] at 0.5 ms.

\subsection{Live corrections from a language model}
\label{app:liverevise}
The initial message names the scanner to approach. At 80 ms the text either confirms or reverses that choice. Scanner identity determines which pair can be resolved while leaving the parcel prior unchanged. GPT-6.3 Astra (high) was used in 512 structured text trials. The model is queried in two ways. \emph{Revise} sends the initial message at reset, then an update during the request or on a subsequent turn. \emph{Fresh} sends both messages at 80 ms. Four parcels form two pairs. At 368 ms the requested pair is disclosed. The active scanner additionally identifies its member. At 460 ms the exact identity becomes public in either case.

We ran 256 randomized adjacent pairs, crossing 32 new layouts, two initial sides, two message outcomes and two clock ratios. Each pair used independent contexts and the same text once per service policy. Each of eight templates covered four layouts. Every response drove six concurrent receivers, each evaluated on the same four potential requests. The score is the fraction completed.

We compare six controllers that differ in how they move while the reply is pending. \emph{Run} starts at 40 ms and pursues the side named first. \emph{Brake} starts identically but decelerates at 80 ms before seeing the new instruction. \emph{Gate} stays at rest. At 160 ms all three follow the final if available, otherwise the first instruction, and accept subsequent corrections. \emph{Late} follows Gate but withholds the reply until 268 ms. \emph{Now} accepts immediate corrections during pursuit. \emph{Model} executes eligible drafts and finals directly.

Let $A$ be the public side named first, $B$ the fair reversal bit and $J=A\mathbin{\mathrm{xor}}B$ the scanner that distinguishes its members. The request $Z$ is independent and uniform over four parcels. At 268 ms one common motion cannot retain both complete groups. At 368 ms a motion can no longer retain members across groups. At 460 ms no pair survives. All three exclusions held on all 32 placements. A group that lacks a member contributes at most one successful identity when active. Switching to the inactive group cannot improve the count because its members remain indistinguishable until 460 ms. At most one scanner assignment can supply two successes. With $B$ hidden through the common motion, even a randomized controller has expected score at most $(2+1)/8$.

In a separate test on 320 layouts, advance notice of which scanner is active yielded 48.40\%, above the blind ceiling of 37.50\%. Pending confirmation can itself carry information. At fixed 75\% marginal forecast accuracy and 30\% pending probability, changing correctness conditional on a pending reply from 25\% to 75\% moved the gain from reversing from $+3.71$ to $-3.71$ points.

\subsection{Braking while the instruction is uncertain}
\label{app:braking}
This comparison estimates braking effects separately for reversals and confirmations under Revise at $k=64$. Both receivers start moving at 40 ms. At 80 ms the service receives a confirmation or reversal. Before its content is available, Brake decelerates toward zero velocity and Run pursues the first instruction. At 160 ms both use the same rule to select a side and both continue accepting updates. On reversals Brake completed 41.02\% and Run 0.78\%. On confirmations Brake completed 35.55\% and Run 44.92\%. The reversal advantage was positive in all 32 layouts after averaging the two directions.

\begin{table*}[t]\centering\small
\caption{Effects of braking and of waiting at rest, in percentage points, with one-sided lower limits and two-sided intervals.}
{\fits{\begin{tabular}{lrrrr}\hline
Contrast & Estimate & Lower 95\% & Two-sided 95\% & Two-sided 97.5\% \\ \hline
Brake $-$ Run, reversal &40.23&37.50&[37.11,43.36]&[36.72,44.14]\\
Reversal effect $-$ confirmation effect &49.61&44.92&[44.14,55.08]&[43.36,55.86]\\
Gate $-$ delayed-information ceiling &8.20&5.86&[5.47,10.74]&[4.88,11.13]\\ \hline
\end{tabular}}}\end{table*}

Gate stayed still until 160 ms and scored 45.70\% across both messages. Withholding all information about the update until 268 ms caps expected completion at 37.50\%. Brake scored 38.28\%, 0.78 points above the cap (95\% interval $[-1.17,2.93]$). On confirmations the paired difference was $-9.38$ points. Across instructions Gate beat Brake by 7.42 points [4.69,9.77].

Holding the receiver fixed, at $k=64$ Gate scored 45.70\% under Revise and 44.73\% under Fresh. For immediate access the scores were 29.10\% and 31.05\%. Neither difference was significant ($p=.180$ and $.166$).

Braking at $k=64$ delayed the median first exclusion from 36.5 to 109 ms after the update. Reweighting the two message outcomes gives a gain over pursuit of $40.23q-9.38(1-q)$ points at reversal rate $q$, positive above 18.9\%. Waiting at rest until 160 ms did better than both at the balanced mixture. At 0.5 ms on the first four placements none of 1,536 grades changed.

\subsection{Velocity closes choices before position does}
\label{app:velocity}
A position test misses losses caused by velocity. In a scalar relaxation with speed cap $v$, acceleration cap $a$ and sufficient time to saturate both ramps, equal opposite reaches require $x+(v/a)u=0$ for position $x$ and velocity $u$. Indeed, integrating the ramp to $v$ leaves a shortfall $(v-u)^2/(2a)$ relative to traveling at $v$ throughout. The opposite shortfall is $(v+u)^2/(2a)$. Equalizing the endpoint distances yields the formula. In 320 layouts, continuing pursuit excluded an opposing member by 121 ms, before the 160 ms release. A discrete balance controller targeting $-50.40$ mm/s scored 47.50\%, versus 39.38\% braking and 34.26\% aiming at center. Waiting from rest also scored 47.50\%.

To find when each trajectory loses a choice, we replay it without the final reply. At each integer tick, before issuing the next control, project measured position and incoming velocity to every allowable entry time. Let $c$ be the first tick at which the minimum gap to a legal entry exceeds 1 $\mu$m for either member of the opposing pair. A command taking effect at $c$ already faces that exclusion.

Live replies separate the two tests. Of 256 reversals, one had no valid final reply. Of the other 255 replies, 209 came while both parcels of the opposite pair were still within reach by position alone, and only nine while both still were once velocity is counted. The difference reflects the distance needed to reverse incoming velocity. Gate and Late shared 218 replies that arrived before their first exclusion. Gate used 215 of them in time and Late used none, so an available answer still has to be used.

Under pursuit, the gap from update to first exclusion was 33--41 ms, compared with 104--114 ms for Brake and 110--120 ms for Gate and Late. Medians from the cue were 36.5, 109, 115 and 154 ms for Run, Brake, Gate and Model. With a draft, Model had 39--64 ms left on 112 trials, versus 145--170 ms on the other 400. The later within-scanner choice had 46--66 ms from the scan (median 54). The quantity $t_{\rm final}-c$ is measured against the trajectory with the final withheld. At and beyond zero a reversal can complete at most one of four requests on that prefix.

For a hypothetical real-time clock divide each recorded delay by 100. If a receiver must wait $g$ simulated milliseconds after the update, the necessary timing test on reversals is
\begin{equation}\eqfit{$\displaystyle \max\{\lceil\delta_i/100\rceil,g\}<c_i-80,$}\end{equation}
where $\delta_i$ is the recorded reply delay, rounded to the next simulation tick. For 255 valid reversal replies, 176 passed during pursuit with immediate permission (Now), 175 with the correct side. Waiting until 160 ms during pursuit (Run) reduced both counts to zero. At that gate Brake admitted 254, including 234 correct. Gate admitted all 255, while Late withheld the answer until 268 ms and admitted none before exclusion.

\subsection{A 10 ms buffer on live replies}
\label{app:buffer}
A reply requested at 80 ms must return within $80k$ wall milliseconds to enter the 160 ms gate. Of 511 valid finals, 45/255 met this condition at $k=32$ and 241/256 at $k=64$. Earliest and median measured delays were 1,952 and 3,031 wall ms. Scaling the median by ten and one hundred gives 303 and 30.3 ms.

After the update at 80 ms, Now acts on receipt while Buffer defers a turn until at least 90 ms. Gate waits at rest until 160 ms. All three ignore drafts and apply valid later edits before the member report. With $s$ wall milliseconds per simulated millisecond, a measured delay $\delta_i$ puts receipt at tick $f_i(s)=80+\lceil\delta_i/s\rceil$. Of 511 valid finals, 246 change direction. A switch at tick 90 already meets the floor, so the earliest command difference occurs at $\min_{i:\,\mathrm{change}}\delta_i/9=216.90$. For each changed direction the only distinct early ticks at finite $s$ are 81 through 89.

Replaying all nine ticks and sorting the $246\times9$ thresholds $\delta_i/d$ for $1\le d\le9$ gives the full step function. At $s=264.09$ the first grade changes. At that point 26 commands have already met the timing condition. Transfer at tick 80 requires a separate zero-delay intervention. At any finite $s$, positive delay costs at least one tick. At observed release ticks Now and Buffer both scored 26.46\%, versus 41.55\% for Gate. At zero delay the 235 correct reversals supplied 136 gains and eight losses. Eleven mistaken direction changes under confirmation supplied another seven gains. Over all trials Buffer gained 6.59 points [4.79,8.35] over Now. On reversals it gained 12.70 [9.18,16.21] for Revise and 12.30 [8.59,16.02] for Fresh. Relative to Gate the overall difference was $-0.05$ points [$-2.05,2.34$]. Per-trial scores differed on 73 of 512 assignments.

In a fixed-delay replay the same imposed wall delay applied to all responses. Missing answers and incorrect directions remained in the score. Replies at or beyond the scanner decision could not change the group. Now never exceeded Gate in mean completion on the 20 delays. At zero, 750 and 4,000 ms the scores were respectively 39.45 versus 46.29, 45.70 versus 46.29 and 22.85 versus 46.29\%.

\section{Buying information or another chance to move}
\label{sec:exchange}
\noindent\emph{Evidence for Section~\ref{sec:moment}. The exchange rate between accuracy and motion.}\par\smallskip
Two upgrades compete for the same catches. One supplies information before the turn, the other adds a time at which to turn. Both predictions were tested on 320 new layouts. Each layout was paired with a second fall whose nominal crossing occurs 12 ms earlier. Release height was lowered and horizontal release positions adjusted to keep nominal crossing coordinates fixed. Horizontal velocities, mass, receiver and observation times stayed fixed. Vertical speed at nominal crossing was lower by about 0.118 m/s.

An initial side starts motion at 40 ms. The correct opposite scanner becomes available at 80 ms. The receiver chooses a transfer time, learns the scanner result at 368 ms and receives the final identity at 460 ms. Both starts and all four uniformly weighted requests are tested. A program specifies one transfer time and a fixed rule for later observations. The optional report gives $b=Z\bmod2$ at 80 ms, identifying the member index within each pair, leaving the side unknown and affecting only program selection.

The first prediction is that a collision forecast at both dates gives a positive gain over fixed 90 ms. Its rule is to wait until 90 ms unless nominal bracket clearance is positive at 80 and nonpositive at 90, using the smaller clearance across both active members at each date. The second prediction is that the best of 80 and 90 ms with the bit beats the best of 80, 85 and 90 ms without it. We resampled 320 whole layouts 20,000 times. On the earlier fall 103 of 20,000 bootstrap thresholds exceeded one.

\begin{table}[ht]\centering\small
\caption{Member information and timing options on paired falls. Counts out of 2,560 per column. Contrasts in points with two-sided 95\% intervals.}
\fits{\begin{tabular}{lrr}\hline
Program or resource & Original & 12 ms earlier\\ \hline
Fixed 80 / 85 / 90 ms &909 / 1007 / 1219&740 / 943 / 1009\\
Original clearance rule &1194&1022\\
Wait unless new collision forecast &1243&1075\\
Two times, no bit ($B$) &1244&1096\\
Two times, perfect bit ($I$) &1270&1234\\
Three times, no bit ($C$) &1250&1210\\
Three times, perfect bit ($J$) &1275&1268\\
Rule $-$ fixed 90 ms &0.94 [0.55,1.37]&2.58 [1.76,3.48]\\
$I-C$ &0.78 [0.39,1.21]&0.94 [0.20,1.72]\\ \hline
\end{tabular}}\end{table}

Both predictions held on the original fall, with one-sided 95\% lower limits of 0.63 and 0.43 points. The rule chose 80 ms on 29 of 640 starts and missed the best common score by one catch. On the earlier fall it chose 80 ms on 233 starts and missed by 21. Predictions of the specific neighbor contact were correct on all 3,840 active cases per fall, including 620 and 847 positives.

Fix a layout and initial direction. For each transfer time $t$, let $S_t$ collect member indices of requests the program completes. The common physical prefix through the scanner decision and cross-side separation certificate prevent one program from catching requests on both sides. Each side has one request of each member index. A program can score at most once per index, and choosing a program before learning the index yields $|S_t|/4$.

Write $U=S_{80}\cup S_{90}$, $m=\max(|S_{80}|,|S_{90}|)$ and $D=S_{85}$. Before averaging over starts,
\begin{equation}\eqfit{$\displaystyle 4B=m,\quad 4I=|U|,\quad 4C=\max(m,|D|),\quad 4J=|U\cup D|.$}\end{equation}
The informed receiver maximizes separately within each index. The uninformed receiver picks one row of the success table. Hence
\begin{equation}\eqfit{$\displaystyle 4[(J-C)-(I-B)]=|D\setminus U|-(|D|-m)_+.$}\end{equation}
A perfect report gains one catch in four exactly when the two original programs catch opposite singletons. If the additional program catches both, the gain disappears. This happened once on the original fall and 85 times on the earlier fall. If the original union contains a single index and the new program catches only the other, the extra switch gives the bit a use it did not have before. This happened zero and five times. In other cases the extra time leaves the bit's value unchanged. The interaction shifted from $-1/2560$ to $-80/2560$ on advancing the fall. The paired shift was $-3.09$ points [$-3.87,-2.30$]. On the earlier fall, 84 of 85 substitutions had a bracket collision at 90 ms on the losing request, with a velocity violation in the other. All five complementary cases also had such a collision. The interaction therefore measures whether the added time creates a new conflict between members or resolves an old one.

\subsection{Noisy information}
\label{app:thirdtime}
At a fixed public start write $w_{ti}$ for the expected reward of program $t$ contributed by state $i\in\{0,1\}$, including its prior probability. Let $B=\max_t(w_{t0}+w_{t1})$, $M_i=\max_t w_{ti}$ and $I=M_0+M_1$. The program set is finite and nonempty. Message law $K_i$ depends only on $i$, and conditional on $i$ the message carries no further information about rewards. Put $\delta=\frac12\sum_y|K_0(y)-K_1(y)|$. Value depends on the channel only through $\delta$ for every finite channel if and only if each column has a maximizing program that also maximizes the row sum. The columns may use different programs. In that case
\begin{equation}\eqfit{$\displaystyle V_K=B+\delta(I-B).$}\end{equation}
To prove this, put $r_y=\min_i K_i(y)$. At most one residual is positive at each output. Then
\begin{equation}\eqfit{$\displaystyle \begin{aligned}V_K&=\sum_y\max_t\sum_i K_i(y)w_{ti}\\
&\le\sum_y\Big[r_yB+\sum_i(K_i(y)-r_y)M_i\Big]\\
&=(1-\delta)B+\delta I.\end{aligned}$}\end{equation}
A common maximizer for the row sum and residual column attains the bound at that output. Conversely a channel revealing the state with probability $\delta$ and otherwise erasing always attains the bound. If only $\delta$ matters, a binary symmetric channel with accuracy strictly between $1/2$ and 1 must attain it too. Each output has positive shared mass and a positive residual for its own column. Equality requires both maxima there, proving necessity.

The arm's columns contain only 0 and $1/4$ by physical separation. If one row covers both indices it maximizes both columns. Otherwise every nonempty row maximizes the sum. Empty columns allow any row. This proves exact scaling for any subset of transfer times. The same calculation multiplies the interaction above by $\delta$ when the same channel is used on both menus.

Outside this geometry, rows $(2,0)/4$ and $(0,1)/4$ violate the criterion. A symmetric 60\% channel scores 0.50, always choosing the first row. An erasure channel revealing the state with probability 0.2 scores 0.55. Both have $\delta=0.2$.

With a uniform index, optimal decoding accuracy is $p=(1+\delta)/2$. For a common channel across starts use $B,I,C$ for averages. If $I>B$, buying the report for the two-time receiver beats adding an uninformed third time exactly when
\begin{equation}\eqfit{$\displaystyle p>p^*=\tfrac12\left(1+\frac{C-B}{I-B}\right).$}\end{equation}
If the denominator vanishes the report has no advantage. A threshold at or above one allows no strict win.

Without a common channel let $A_x$ indicate opposite singletons at 80 and 90 ms, $q=\Pr(A_x=1)$ and $\delta_x=2p_x-1$, where $p_x$ is Bayes decoding accuracy conditional on public start $x$. With $d=\mathbb E\delta_x$,
\begin{equation}\eqfit{$\displaystyle \frac{\max(0,d+q-1)}4\le V-B=\frac{\mathbb E[A_x\delta_x]}4
\le\frac{\min(q,d)}4.$}\end{equation}
The bounds follow by comparing $A_x\delta_x$ with $A_x+\delta_x-1$, $A_x$ and $\delta_x$. Both are attainable by allocating revelation to conflict starts first for the upper endpoint, or other starts first for the lower, erasing otherwise. A fractional last allocation handles any intermediate budget. Allocation depends on public start alone.

Reveal the index on 384 starts and erase on 256. Either allocation has average optimal accuracy $(384+256/2)/640=80\%$. On the original fall, including all 26 conflict starts among the 384 puts the report 0.78 points ahead of a third time. Omitting the 26 puts it 0.23 behind. The earlier fall has 138 conflict starts, giving $+0.94$ or $-4.45$ points.

With a common channel the threshold was 61.54\% [53.33,73.81] on the original fall and 91.30\% [85.13,98.11] on its paired alternative. The increase was 29.77 points [18.48,38.96]. At 80\% the report's lead was $+0.38$ points [0.09,0.66] and $-1.22$ [$-1.88,-0.56$] respectively. At 0.5 ms count gains for report and extra switch were (27,5) on the original fall and (135,112) on the earlier fall. At 0.25 ms on the first 32 layouts they were (4,0) and (13,11). Refinements interpolated the same millisecond references at constant acceleration. At 1 ms joint speed prevented full-information direct catches of one target on layout 245 on both falls from either launch (0 or 40 ms); the 80 and 85 ms programs caught it.

\par\addvspace{16pt}\noindent{\Large\bfseries Part II. Extensions of physical choices}\par\nobreak\vskip3pt
\section{Comparing robots and reports}
\label{app:information}
\noindent\emph{Extends Section~\ref{sec:choices}. Theorem~\ref{thm:value} compares histories of one robot. Here we compare different robots, and different streams of reports for the same robot.}\par\smallskip
At dates $t=0,\ldots,T-1$ the robot observes the report history $H_t$ before acting. Timing and silence are observable. A finite experiment $P$ is a joint law of reports and goal $Z\in G$, independent of control. The public plant is deterministic, with state including controller memory and task-monitor history. A complete path $x$ has mark $W(x)\subseteq G$ of goals it satisfies. Pad early endings with forced actions. Write $V_A(P)$ for optimal completion probability on plant $A$.
\paragraph{Too late.} We first ask when a report comes too late to matter. Let $R(h)$ be the union of marks below physical prefix $h$. Extension can only shrink $R$. For a fixed world, disclosure time $e$, pending policy and endpoint, let $Y(a,j)$ grade the trajectory when packet $a$ takes control at $e+j$. Its dispatch window is $W_a=\{j:Y(a,j)=1\}$ and the menu window is $\bigcup_a W_a$. For two individually feasible exclusive goals, let $\tau$ be the greatest number of initial actions shared by successful trajectories for both. If a trajectory wins both, set $\tau=\infty$ and $V=1$. Otherwise
\begin{equation}\eqfit{$\displaystyle V(H)=\mathbb E\max_{z\in\{l,r\}}\Pr(Z=z\mid H_\tau).$}\end{equation}
\begin{proof}
Conditional on the history through $\tau$, a deterministic policy takes the same first $\tau+1$ actions. By maximality at most one goal can succeed, even with later reports. Follow a longest common prefix, storing reports, and execute a successful suffix for a posterior maximizer to attain the bound.
\end{proof}
For nested histories with right probabilities $p,p'$, the gain is $\mathbb E[|p'-1/2|-|p-1/2|]$. It is strictly positive exactly when a positive-mass coarse cell assigns positive probability to refined beliefs strictly on both sides of $1/2$. If exact identity is first authorized at $D$, put $m_z(t)=\Pr(Z=z,D>t)$. Then $V(D)=1-\min\{m_l(\tau),m_r(\tau)\}$. For $D_E\le D_L$ independent of identity, $V(D_E)-V(D_L)=q\Pr(D_E\le\tau<D_L)$, where $q$ is the minority prior.
\subsection{Physical comparison}
Order leaf types by inclusion. At each earlier date retain distinct maximal child types, with an executable representative. Recursively define
\begin{equation}\eqfit{$\displaystyle U\preceq W \iff (\forall u\in U)(\exists w\in W)\ u\preceq w.$}\end{equation}
A single matching child must cover the entire continuation. Finitely many types exist at each depth by induction from at most $2^{|G|}$ leaf types.
\begin{theorem}[Physical Comparison]
For reduced roots $Q_A,Q_B$ with the same dates and goals, $Q_A\preceq Q_B$ if and only if $V_A(P)\le V_B(P)$ for every finite experiment $P$.
\end{theorem}
\begin{proof}
Simulate the source policy internally and choose a matching successor before the next report. Terminal inclusion preserves success. Discarded choices are similarly simulated by retained representatives, which are executable on the original plant. Conversely sample every successful source path--goal pair with positive mass, announcing the next source edge before each action. This experiment is drawn before motion. Following announcements wins surely. A target winning surely must cover every marked goal of every announced path. Identical prefixes force identical target actions. At leaves inclusion holds, and backward induction supplies a matching target child for each source child. Children with no success are covered by any target child by induction from the empty mark. If the source has no successes the claim is immediate. Antisymmetry follows by mutual domination of antichains and induction from leaf inclusion.
\end{proof}
For approximate simulation let $E_A=\{(x,z):z\in W_A(x)\}$. A tracker $K$ observes the incoming source edge at each date and chooses a target edge causally, possibly randomly. Set $c_K(x,z)=\Pr_K(z\in W_B(y)\mid x)$. For nonempty $E_A$,
\begin{equation}\eqfit{$\displaystyle \begin{gathered}\rho=\max_K\min_{(x,z)\in E_A}c_K(x,z),\\
 V_B(P)\ge\rho V_A(P),\quad \sup_P(V_A(P)-V_B(P))=1-\rho .\end{gathered}$}\end{equation}
\begin{proof}
Feed an optimal source policy to the tracker. Each success survives with probability at least $\rho$. For sharpness apply finite minimax to deterministic causal trackers and winning path--goal pairs, with target grades as entries. The resulting worst-case distribution defines the edge experiment above, with source success one and target at most $\rho$.
\end{proof}
At fixed full-support prior $p$ with all goals attainable the sharp additive loss is $1-\rho_p$, where $\rho_p=\max_K\sum_z p_z\min_{x:(x,z)\in E_A}c_K(x,z)$. Minimax applies by choosing one winning path per goal, then drawing the goal from $p$.
\subsection{Posterior sufficiency}
Write $p_t=\Pr(Z=\cdot\mid H_t)$ and $R_v$ for the union of marks below $v$. For child $a$, its completion $C(a)$ adds $G\setminus R_a$ to every leaf. This preserves and reflects comparisons within the child.
\begin{theorem}[Posterior Sufficiency]
For a fixed reduced tree the separate laws of $p_t$ determine optimal completion for every experiment if and only if the joint law of the posterior path does. Both are equivalent to equality of all completed child types at every internal node. Equivalently, apart from constant grades, goals partition into disjoint date blocks $D_t$, and at date $t$ one action selects a winning subset of $D_t$ from a fixed menu $A_t$, with later choices unable to change those grades.
\end{theorem}
\begin{proof}
At a passing node put $I=\bigcap_a R_a$. A goal outside $I$ is credited in some completed child, hence guaranteed in every completion. In each original child it is absent or guaranteed. Project onto $I$: the completed types coincide, so the projected trees coincide. Thus the action settles a subset of $R_v\setminus I$ and leaves the same future menu on $I$. Iterate this factorization. For the resulting product, $V=\pi(W^*)+\sum_t\mathbb E\max_{A\in A_t}p_t(A)$, where $W^*$ are constant winners and $\pi$ is the prior. Each maximum is attainable at its date. If equality of completed types fails, advancing a fair bit independent of the goal and prior reports can improve the decision while leaving each realized posterior unchanged. This establishes necessity of the joint-path test as well.
\end{proof}
For necessity, descend through common product choices to the first failing node. Remove previously settled labels, scoring them as failures in the remaining problem. Let $\mathcal K(p)$ be the convex set of attainable vectors of child values over future experiments with prior $p$. Randomly selecting and announcing an experiment makes this set convex. Suppose every interior $p$ admits a child maximizing every vector in $\mathcal K(p)$. For each child $a$ let $P_a$ be the interior priors where it is such a maximizer. These sets are relatively closed, since for each finite reporting kernel child values are maxima of finitely many linear functions of the prior, and the inequalities can be intersected over kernels. Every $P_a$ is nonempty. Indeed the edge experiment for child $a$ makes it strictly better than every incomparable sibling. Mix in a sufficiently small full-support identity experiment, announcing the component at the next date, to preserve strictness.

The finite closed cover of the connected simplex interior has connected intersection graph. If $p\in P_a\cap P_b$, children $a,b$ tie in every experiment of prior $p$. Insert any experiment of prior $s$ with probability $\epsilon>0$ small enough that $p-\epsilon s\ge0$, using the residual prior and full revelation at the next date otherwise. Compare this with revelation in both components. Subtracting the ties gives $x_a-x_b=s(R_a)-s(R_b)$ for the inserted child values. Thus the completed child values agree for every experiment, and Physical Comparison identifies their types. Connectivity makes all completed children equal, contradicting failure.

Consequently some interior prior has no universal maximizing child. Two experiments suffice to have disjoint maximizing sets. Group coordinates identical throughout $\mathcal K(p)$, and choose a point in its relative interior off the finitely many proper pairwise equality hyperplanes. Its maximizers form one class. Another vector makes that class strictly suboptimal. Use a fair independent bit to select the experiments, disclosing it at the current decision in the early arm and at the next report in the late arm. Both arms then use identical reports. The bit leaves the goal posterior unchanged, so the realized posterior paths agree, while averaging the separate maxima strictly exceeds maximizing their average. Earlier product choices settle disjoint labels and cannot erase the gain. For any full-support prior $\pi$, insert this construction into a first-report cell of mass $\eta$ with $\pi-\eta p\ge0$, revealing the residual goals immediately. The gain is multiplied by $\eta$. This proves necessity even for fixed full-support priors.
With at most one goal per leaf, this product has at most one branching date. Hence joint posterior laws suffice exactly when no reduced path branches twice.

\subsection{Ranking reversal}
For three goals $L,C,R$, isolate $i\in\{L,R\}$ at history $H$, or retain the pair $C,j$ until history $K$. Write $p,q$ for the respective posteriors, with $H$ retained in $K$. Put
\begin{equation}\eqfit{$\displaystyle x_i=\mathbb E[\min(q_C,q_j)\mid H],\qquad h_i(x)=(2p_i-1+x)_+.$}\end{equation}
\begin{lemma}[Hinge decomposition]
$V_i=\mathbb E[1-p_i-x_i+h_i(x_i)]$, with $0\le x_i\le\min(p_C,p_j)$ and $h_i(x_i)\le[p_i-\max(p_C,p_j)]_+$.
\end{lemma}
\begin{proof}
The pair is worth $1-p_i-x_i$ by the sum-minus-minimum identity. Maximizing against $p_i$ adds the hinge. The bounds follow by conditional averaging.
\end{proof}
\begin{theorem}[Reversal Bound]
For mirrored three-goal trees with uniform prior and matched posterior laws at each date, the maximum absolute interaction $|I|$ is $2/9$, where $I=(V_{LB}-V_{LA})+(V_{RA}-V_{RB})$.
\end{theorem}
\begin{proof}
Couple the first beliefs $p$ and let $r_L=(h_L(x_{LB})-h_L(x_{LA}))_+$ and $r_R=(h_R(x_{RA})-h_R(x_{RB}))_+$. Put $l=\mathbb E r_L,r=\mathbb E r_R$. Then $I\le l+r$ since affine terms cancel. Positive events are disjoint. The hinge bound gives $r_L\le p_C$ and $r_R\le p_C$, so $l+r\le\pi_C$. On the left event $p_R\ge r_L$, on the right $p_R\ge p_C+r_R\ge2r_R$, giving $\pi_R\ge l+2r$. Also $p_R\ge |x_{LB}-x_{LA}|+r_R$: on the right event the absolute difference is at most $p_C$, and otherwise it is at most $p_R$. Matching second marginals gives equal means of the two errors, so $\mathbb E|x_{LB}-x_{LA}|\ge2l$ by the unit Lipschitz hinge. Thus $\pi_R\ge2l+r$, and $3(l+r)\le2\pi_R$. Exchange labels for $3(l+r)\le2\pi_L$. Uniformity yields $2/9$. Interchange streams for the opposite sign.
\end{proof}
For attainment give mass $4/9$ each to $(2,1,1)/4$ and its reflection, revealing $C$ otherwise. On the left-heavy cell $A$ reveals identity next, while $B$ gives the uniform posterior with probability $3/4$ and reveals $L$ otherwise. Exchange $A,B$ and $L,R$ on the right-heavy cell. The second laws match; each directional gain is $1/9$.

\paragraph{A physical ranking reversal.}
A physical realization with one parcel and mirrored trees tests whether two streams with matched beliefs exchange ranks. Of 320 mirrored pairs, 298 passed the complete test at 1 ms, 262 at 31.25 microseconds and 244 across all tested grids. The finest grid missed the planned confidence criterion.

\subsection{Forecast delay}
\label{app:latehint}
On a finite tree the first action selects a menu, the second a set of goals in that menu, and the last a feasible goal. The early receiver observes $H$ independent of $Z$ before opening. Both see $w=(H,Y)$ before the second action and $Z$ before the last. Let $p$ be the prior with $n$ positive coordinates and $q$ the posterior at $w$. Write $V,U$ for optimal early and delayed completion.
\begin{theorem}[Forecast-Delay Bound]
For arbitrary menus and refinement channels,
\begin{equation}\eqfit{$\displaystyle U\ge \frac{2V^2}{1+\sqrt n},\qquad
 V-U\le\frac{\sqrt n-1}{\sqrt n+1}\quad\text{if }V=1\text{ or }n\ge9.$}\end{equation}
\end{theorem}
\begin{proof}
Fix a deterministic early optimum. Let $S(w)$ be its retained set and $r_i=q_i1_{\{i\in S(w)\}}$, so $V=\mathbb E\sum_i r_i$. The delayed receiver independently draws $H'$ from its marginal and executes the corresponding opening. After $w$, sample $i$ from $q$, then $Y'$ conditional on $H',Z=i$, and use the second action for $w'=(H',Y')$. Relative to independent transcripts the joint density is $K=\sum_i q_iq_i'/p_i$. Symmetrizing the success bound and applying AM--GM gives
\begin{equation}\eqfit{$\displaystyle \begin{aligned}U&\ge\mathbb E K\frac{q(S(w'))+q'(S(w))}{2}
 \ge\mathbb E K\langle\sqrt r,\sqrt{r'}\rangle\\
 &=\|M\|_F^2,\qquad M=\mathbb E[(q/\sqrt p)(\sqrt r)^\top].\end{aligned}$}\end{equation}
Put $v=\sqrt p$, $T=v^\top Mv$. Cauchy--Schwarz over transcripts and coordinates gives
\begin{equation}\eqfit{$\displaystyle V^2\le \left(\mathbb E\sum_i\sqrt{p_i r_i}\right)
          \left(\mathbb E\sum_i r_i^{3/2}/\sqrt{p_i}\right)
       =T\,\mathrm{tr}(M).$}\end{equation}
Here $q_i\sqrt{r_i}=r_i^{3/2}$ and $\sum_iq_i=1$. Finally $T\,\mathrm{tr}(M)\le\|M\|_F^2(1+\sqrt n)/2$ by the Frobenius products with the unit matrices $vv^\top$ and $I/\sqrt n$, whose mutual product is $1/\sqrt n$. For $n\ge9$ the bound on $V-U$ follows by monotonicity of $V-2V^2/(1+\sqrt n)$ on $[0,1]$.
\end{proof}

\paragraph{Attainment, and a Panda with seats.}
For a prime power $k$, take uniform points in $\mathbb F_k^2$ and the $k+1$ line partitions. A uniform independent status names one of $b$ directions, $2\le b\le k+1$. The next report names the line through the goal in that direction, and the last names the point. The opening selects a direction and then one line. Lines of distinct directions intersect once, hence $V=1$ and $U=1/b+(1-1/b)/k$. For $b=k+1$ this equals $2/(k+1)$, which attains the bound at $V=1$ with $n=k^2$. Delivering a forecast that says nothing about the goal one step late then costs $(\sqrt n-1)/(\sqrt n+1)$.

Retaining $m$ of the $k+1$ directions until the refinement recovers part of this loss,
\begin{equation}\eqfit{$\displaystyle U_m=\frac{m+(k+1-m)/k}{k+1}.$}\end{equation}
On a simulated Panda, dividers separate banks and rows of seats for a sprung probe. All 48 held-out placements realized the required menus at 1 ms, and six were also tested at 0.5 and 0.25 ms. With one retained direction, losses were $1/3,1/2,3/5$ for 4, 9 and 16 goals. Lowering the row dividers to 5 mm erased all three.

\section{Changing the motion while waiting}
\label{app:window2}
\noindent\emph{Extends Section~\ref{sec:window}. A closed-form window for two targets, and a measured window under contact.}\par\smallskip
\subsection{A sharp planning window}
\label{app:sharp}
Consider a known linear plant with scalar terminal output $c+\sum_k K_k u_k$ and componentwise command bounds $|u_{kj}|\le1$. Each held command contributes any value in $[-b_k,b_k]$ with $b_k=\|K_k\|_1$ by taking $u_k=\alpha_k\,\mathrm{sign}(K_k)^\top$. Aggregate the impulse response over each permitted command before taking its norm. Write $B=\sum_k b_k$. The command clock is common and there are no intermediate constraints. Let $V(X)$ be the best success over a class $X$ of contingent plans and $\Delta_{\rm plan}$ the gain of the flexible class over the simple one defined next.

Two targets lie at $c\pm d$ with $d>0$. Identity is disclosed at one of two possible dates with cumulative authority $0<b_1<b_2<B$. Here subscripts denote cumulative amounts at reports. Let $a_-,a_+$ be the joint masses of the early requests and $e_-,e_+$ the late ones, all positive. A simple plan holds one normalized amplitude until disclosure. A flexible plan can change it while waiting. Both can use all remaining authority after disclosure. Then
\begin{equation}\eqfit{$\displaystyle \boxed{\quad\Delta_{\rm plan}>0\quad\Longleftrightarrow\quad
 B-\frac{2b_1b_2}{b_1+b_2}<d\le B-b_1.\quad}$}\end{equation}
Put $r_i=B-b_i$. If $d\le r_2$, a zero prefix keeps both options. If $r_1<d\le B$, only one can survive the first date. Reachable intervals are nested along the pending path, so a constant extreme toward the aggregate favorite is optimal. Neither is possible for $d>B$. In the remaining regime a flexible plan can keep both early options at zero and then move $d-r_2\le b_2-b_1$ toward the more probable late target. A single amplitude can do both jobs precisely when $(d-r_2)/b_2\le(r_1-d)/b_1$. Otherwise it sacrifices either the late target or an early alternative. Writing $a=a_-+a_+$, the gain inside the window is
\begin{equation}\eqfit{$\displaystyle a+\max(e_-,e_+)-\max\{a,a_-+e_-,a_++e_+\}.$}\end{equation}
With $x=b_1/b_2$ and $z=(B-d)/b_2$ the window is $x\le z<2x/(1+x)$. Its width in $d$ is largest at $x=\sqrt2-1$. The law predicts a plateau in authority coordinates. A nonlinear conversion to clock time can stretch or compress it.

Across 524,288 independently checked random and boundary cases the window agreed with exhaustive success-subset enumeration. Of 21,600 oscillators with held 10 ms commands, 8,693 admitted at least one profitable first report date. On 2,048 layouts of a flexible payload there was no gain, because one constant amplitude attained the maximum at every date.

\subsection{A window under contact}
\label{app:push}
In contact tasks an analytic reachable interval is rarely available. We restrict the choice to a finite menu of pending motions, each followed by a fixed feedback skill after disclosure. For public state $x$, report $j$ and pending motion $a$, write $M_{aj}(x)$ for conditional success and $p_j$ for the probability of that report. Select $\hat a=\arg\max_a\sum_j p_j\hat M_{aj}(x)$.

Let $a^*$ be a best menu row and let $e_a=\sum_jp_j(\hat M_{aj}-M_{aj})$. Subtracting the two estimated scores gives
$0\le V^*-V_{\hat a}\le e_{\hat a}-e_{a^*}\le\max_a e_a-\min_a e_a$.
A common model bias cancels. If all rows make the same errors on an outcome, improving prediction for that outcome cannot change the choice. We fit all conditional grades jointly so a change of report prior requires only a new weighted sum. A timer receives the same menu, reports and calibration data, averaging grades by disclosure date.

\paragraph{A timed correction on FetchPush.}
We added a second candidate goal and disclosed the final choice after 12, 24, 32, 38 or 42 of 50 ticks of 40~ms. The policy knew both candidates, the provisional goal, correction probability and disclosure tick. It received no simulator reward or final choice before the correction. Both possible outcomes shared the same pre-report policy on each layout. Candidate prefixes waited, pursued either goal, staged behind the object, approached the midpoint of the two staging points, or pursued the provisional goal for eight ticks and held. We used a joint regression forest on 1,024 calibration layouts and a separate 256-layout development set .

At reversal probability 0.30, the geometry-aware menu achieved 90.93\% on 1,024 new layouts versus 89.18\% for the time-only choice, a paired gain of 1.75 points $[0.47,3.03]$. The best global rule selected in calibration scored 87.57\%. Immediate pursuit and revision scored 85.04\%, and waiting 69.14\%. An oracle choosing the best row from both counterfactual grades reached 97.36\%. The gain came from the latest date. At tick 42 the geometry-aware policy gained 10.24 points $[6.79,13.69]$. Across earlier dates it lost 0.40 points $[-1.71,0.90]$. Median and 95th percentile decision times were 3.26 and 4.93 ms.

\paragraph{Predict first, then intervene.}
We predicted outcomes on 512 further layouts before running them, each at both 38 and 42 ticks. For each goal we flagged a potential recovery if the timing-only prefix had predicted success below one half and the selected prefix at least one half. Both policies spent the first 40 ms tick without issuing motion. At tick 42, 89 of 146 flagged branches were recovered. Across all 1,024 goal branches, selection recovered 148 and lost 21. Weighting the two goals at 0.70 and 0.30, completion rose from 74.41\% to 83.34\%, a gain of 8.93 points $[6.80,11.05]$. At tick 38 it changed by $-1.17$ points $[-2.54,0.20]$. The paired change in advantage over four ticks was 10.10 points $[7.50,12.69]$. Charging the idle tick only to the learned selector still gave a 9.84-point lead at tick 42.

\paragraph{Predicting the window.}
A travel-time heuristic predicted a maximum at tick 18 when a dense sweep peaked at 40, and the original model lost on average to a separately calibrated timer in all 14 conditions. We therefore recalibrated. Four-fold predictions on 128 calibration scenes estimated the gain from consulting geometry at each of 24 dates. The largest predicted gain was 8.83 points at tick 40, which was also the date of the largest observed gain on 256 test scenes. That gain was 13.75 or 5.55 points depending on how a calibration tie between immediate pursuit and compromise staging was resolved.

We froze a further comparison on 512 fresh scenes. The timer averages tied maximizers. A gate consults geometry at the five dates where estimated improvement exceeded 1.5 points, using the timer elsewhere. The predicted peak again occurred at tick 40, with an 8.12-point improvement over the tied timer. At that date the selected prefix reached 89.36\%, exceeding even the strongest fixed row on these scenes by 4.30 points (simultaneous radius 3.93 points over the two selectors and six comparisons). At ticks 46--49, the strategies tied. They could still serve the provisional goal.

Across the 24 dates, success was 84.09\% for timing, 85.32\% for always consulting geometry and 84.92\% for the gate. Gating gained 0.82 points $[0.61,1.02]$ over timing and lost 0.40 points $[-0.82,0.04]$ relative to always consulting. Mean single-decision time including feature construction fell from 3.35 to 0.75 ms. These times exclude simulator stepping.

\paragraph{Against receding-horizon control.}
On 64 layouts we compared the learned choice with a discrete MPC that evaluates waypoints behind each goal, their midpoint, the current position and above the object over eight steps with a first-order gripper model. With the report at tick 38, MPC completed 92.34\% and the learned choice 88.44\%, a difference of $-3.91\pm7.35$ points. At tick 42 they completed 52.34\% and 78.91\%, a difference of $26.56\pm10.40$ points. The fixed midpoint prefix completed 91.25\% and 54.53\%.

\paragraph{A menu with no headroom.}
On 512 new RoboSuite Stack scenes we asked the arm to lift one of two objects after a correction. With 256 calibration layouts, scene conditioning achieved 73.42\% versus 69.08\% for one global prefix and 73.83\% for the time-only rule. The paired difference versus timing alone was $-0.41$ points $[-0.87,0.05]$. Even the best row chosen with knowledge of both outcomes reached only 75.25\%. Thus the menu leaves little room to exploit geometry on this task.

\section{When to use a report}
\label{sec:jitter}
\noindent\emph{Extends Section~\ref{sec:moment}. The time at which a report is available, and the force the robot may use, both limit what it is worth.}\par\smallskip
\subsection{Dispatch under uncertain lag}
Fix the public start, the disclosed goal, the motion before dispatch and the skill after takeover.
Let $W=\bigcup_i[\ell_i,u_i]\subset[0,T]$ be the disjoint closed components of successful motion onset times, assumed finite. A dispatch at $d$ takes effect at $d+\lambda$, where $a\le\lambda\le b$ and $a\ge0$. We require success for every allowed lag. A collision before takeover is part of failure even if the final pose is correct.

\paragraph{Dispatch theorem.}
The robust dispatch set and last useful report time are
\begin{equation}\eqfit{$\displaystyle S=\bigcup_i[\max(0,\ell_i-a),u_i-b],\qquad D=\max S,$}\end{equation}
where reversed intervals are empty and $\max\varnothing=-\infty$.
For a report at $r\ge0$, the success indicators under free scheduling and immediate dispatch are $\mathbf 1\{r\le D\}$ and $\mathbf 1\{r\in S\}$. Thus, for a continuous report CDF $F$, the price of immediacy is
$F(D)-\sum_{[l,u]\subseteq S}^{\rm components}(F(u)-F(l))$.
Indeed, the connected interval $[d+a,d+b]$ must lie in one component of $W$. Solving the two endpoint constraints gives $S$. One may wait for its last point exactly when the report arrives by that point. Integrating gives the claim. A permission calendar $K$ simply replaces $S$ by $S\cap K$ for feasibility. Adding one permitted time $s\in S$ gains $[F(s)-F(D_K)]_+$ where $D_K$ was the previous last permitted feasible time, assuming a finite calendar. Under partial disclosure the controller must choose a single dispatch for each indistinguishable cell. Averaging goal-specific maxima then gives only an upper bound.

\begin{figure*}[t]\small
\begin{minipage}[c]{.752\textwidth}\includegraphics[width=\linewidth]{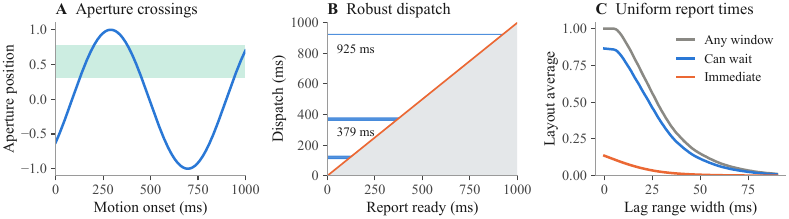}\end{minipage}\hfill
\begin{minipage}[c]{.236\textwidth}\captionsetup{font=scriptsize,skip=0pt}\caption{\textbf{Waiting for a safe moment to dispatch.} One layout and averages over 16,384 layouts. A. Success requires crossing in the shaded band. B. Blue regions admit every lag in $[15,75]$ ms. Gray violates causality. The red diagonal forces immediate dispatch. Raising the upper lag to 76 ms erases the top strip and shifts the next endpoint from 378.53 to 377.53 ms. C. With lag midpoint fixed at 45 ms, the probability that any window exists exceeds the fraction of uniform arrivals that can exploit it. Curves average 16,384 independent layouts.}
\end{minipage}
\end{figure*}

\paragraph{The price of immediacy.}
Consider an instantaneous crossing at $t\in[0,1]$ with $|\sin(\omega t+\phi)-x|\le c$, where $\omega\in[7,25]$, $|x|\le .65$, $.06\le c\le .34$ and $\phi$ is uniform on a full period. A full window has width $w=(\arcsin(x+c)-\arcsin(x-c))/\omega$. All parameters are drawn independently and uniformly on 1,048,576 layouts, with lag in $[15,75]$~ms. Uniform independent report times gave 6.56\% guaranteed completion with waiting versus 0.33\% with forced dispatch, a paired gain of 6.23 percentage points (95\% normal interval 6.19--6.27). Constant 45 ms lag gave 86.52\% with waiting. These rates measure a worst-case guarantee over lag, averaged over layouts and arrivals.

\paragraph{What the scheduler must observe.}
With a uniform phase, what a scheduler gains by waiting without observing the phase can be computed exactly. Conditional on $(\omega,x,c)$, a dispatch independent of phase at any $d\in[0,1-b]$ succeeds with probability
$\rho=\omega[w-(b-a)]_+/\pi$.
Indeed, each of the two safe arcs loses $\omega(b-a)$ radians at its trailing end. Translating the phase by $\omega(d+a)$ preserves uniformity. If arrival is independent of phase, conditioning on it and any random seed leaves this argument intact. No scheduler blind to phase can improve on immediate response, even with the frequency and clearance. With uniform arrivals its value is $(1-b)\mathbb E\rho$. With known phase a single layout-specific release $s=D$ and dispatch $\max(r,s)$ attains the full waiting value on every layout with a feasible window. Thus the value of waiting in this example measures the value of observing the physical phase.

In a secondary analysis we selected one release from 1,001 millisecond ticks on 16,384 separate layouts. For uniform arrivals its exact score on a layout is $s\mathbf 1\{s\in S\}+|S\cap(s,1]|$. The selected 901 ms release scored 0.3365\% on the same 1,048,576 layouts, only 0.0031 percentage points above immediate (paired 95\% interval $[-0.0068,0.0131]$). Knowing the layout improved on that release by 6.22 points $[6.18,6.26]$.

\paragraph{When fixed waiting helps.}
A second, nonstationary test places two ballistic parcels above a translating bracket. A correct reversal becomes available at one of seven times from 40 to 320 ms. We trained one release per arrival or one shared release on 128 layouts and evaluated on 128 others. The bracket must fit the target at crossing and avoid both parcels with its rails. At 0.5 ms resolution the arrival-specific rule gained 1.34 points over immediate switching (95\% paired layout bootstrap $[0.25,2.46]$, 4,000 resamples) but exactly zero over a shared 120 ms release. The shared release already implements the selected motions. Together the tasks separate the benefits of delaying motion, observing geometry and conditioning on arrival.

\subsection{Physical capacity required by a report}
\label{app:capacity}
Take two mutually exclusive goals and a finite public deterministic tree with all fixed contract clauses enforced. Each successful path $h$ requires resource $f(h)$, for example peak sampled force. Changing a cap $F$ affects only eligibility. Let $e_z$ be the minimum cost of winning goal $z$ and $b_t$ the minimum of $\max(f(h_0),f(h_1))$ over winning pairs sharing at least $t$ initial commands. Empty minima are infinite. These costs are nondecreasing in $t$ because the pairs are nested. Let $a_t=\mathbb E\max_z p_t(z)$, $a_{-1}=\max_z\pi_z$ and $\eta_t=a_t-a_{t-1}$. Then
\begin{equation}\eqfit{$\displaystyle V(F)=\max_z\{\pi_z\mathbf 1[e_z\le F]\}+\sum_{t\ge0}\eta_t\mathbf 1[b_t\le F].$}\end{equation}
If only one goal is feasible, a fixed choice suffices. Otherwise take the last $t$ with $b_t\le F$. Following a witnessing pair to that point and choosing a posterior maximizer attains $a_t$. After the next command no prefix preserves both goals, so even arbitrary later information cannot improve this value. Telescoping proves the identity. The increments are nonnegative by convexity. If $g_t$ retains the previous maximizing label on ties, each increment equals $\mathbb E[|2p_t(1)-1|\mathbf 1\{g_t\ne g_{t-1}\}]$ by conditioning the previous guess one step back.

Delaying all reports by $r$ actions without introducing timing information moves each increment to $t+r$. Therefore the loss is $\sum_t\eta_t\mathbf 1\{b_t\le F<b_{t+r}\}$. Integrating the lost value above a fixed guess relative to an unlimited cap from $b_0$ to infinity gives $\sum_{t:b_t<\infty}\eta_t(b_t-b_0)$ when $b_0$ is finite, by summing rectangle areas. This identity quantifies why a delay and an increase in permissible force can interact in either direction.

\section{Computing choices, and errors in the model}
\label{app:orderflow}
\noindent\emph{Extends Section~\ref{sec:law}. How quickly the best compatible set can be found, what computation costs in motion, and how far a wrong model can mislead.}\par\smallskip
\subsection{Ordered plants and maximum flow}
Fix finitely many scenarios $i$ with masses $p_i$, each specifying a goal and an exogenous sequence of reports. In a general finite plant the family of jointly achievable sets can be large. With an ordered state, one whose feasible vectors are closed under coordinatewise minimum and maximum, the best set can be found by a maximum flow. Discard individually impossible scenarios without renormalizing. Each remaining scenario tests a closed interval $[l_i,h_i]$ on one coordinate $v_i$ of the plan, such as a terminal state or a state from which a disclosed request is still viable.

\paragraph{Joint preservation theorem.}
Suppose $X$ is a nonempty compact set of finite-dimensional state vectors closed under coordinatewise minimum and maximum. Let $m_i$ be the least vector in $X$ satisfying $x_{v_i}\ge l_i$. Define $i\prec j$ if $(m_i)_{v_j}>h_j$. Then $\prec$ is a strict partial order. A collection of requests can be preserved jointly if and only if it contains no comparable pair. Its optimal probability is the maximum weight of an antichain.

\begin{proof}
Minimize each coordinate separately under the lower requirement and take the minimum of the resulting finite list of vectors. Closure gives $m_i$. Individual feasibility rules out $i\prec i$. If $i\prec j$, meeting the lower requirement of $i$ forces the lower requirement of $j$ and violates its upper bound. This proves transitivity and necessity. Conversely, take the coordinatewise maximum of the $m_i$ in any nonempty antichain. Each lower requirement holds, and none of its constituents violates any selected upper bound. The maximum is legal and satisfies the entire collection. The empty collection is immediate.
\end{proof}

This applies to a scalar plant on a finite grid, or with a closed successor graph, whose successors form an interval with nondecreasing lower and upper endpoints. Taking minima or maxima of two transitions preserves both inequalities. It also applies on a branching history tree. An edge represents a command chosen from the history then available. If the observation branches only after commitment, all branches inherit that same successor.

\paragraph{A control algorithm from the proof.}
For a disclosed terminal interval, propagate the interval backwards to its report date using the ordered successor bounds. For each viable request, propagate its lower requirement back to the root, then follow the smallest feasible successor forward. These paths give every $m_i$. Make two copies of each request and connect source to left and right to sink with capacity $p_i$. Join left $i$ to right $j$ with capacity two whenever $i\prec j$. With surviving mass $W$, weighted antichain duality gives
\begin{equation}\eqfit{$\displaystyle V(X)=W-\mathrm{maxflow}.$}\end{equation}
This duality~\citep{Dilworth1950,Goemans2004} also yields a controller. Take the requests whose left copies are reachable from the source in the residual graph but whose right copies are not. Execute the maximum of their least paths, switching to a viable suffix upon disclosure. No sampling of future reports is required.

A partial feasible flow $F$ already gives $V(X)\le W-|F|$. If a simple executable plan scores $s$, stop once $W-|F|-s\le\epsilon$. If an upgrade only deletes conflicts, the old flow on deleted arcs bounds the benefit from above, since the remaining flow is still feasible.

\paragraph{Flow dual.}
Given a cut of capacity at most $W$, let $P,Q$ be the request indices with left and right copies on the source side. All strict successors of $P$ belong to $Q$. Thus $P\setminus Q$ is an antichain with weight at least $p(P)-p(Q)$, which equals $W$ minus cut capacity. Conversely for any antichain $A$, put its strict successors in $Q$ and set $P=A\cup Q$. Transitivity makes this cut finite and of capacity $W-p(A)$. Max-flow min-cut proves equality, and residual reachability after a maximum flow supplies the optimal set.

\paragraph{Cost.}
An ordered grid with $N$ states, $T$ ticks and $n$ interval requests admits a monotone-deque Bellman solver in $O(TN+n)$ time. The construction above costs $O(Tn\log N+n^2)$ before the flow, whose graph depends only on requests. On four scalar tasks of 1,024 layouts each it returned the Bellman optimum on every layout and was 2.19 to 4.07 times faster when both were compiled. With 1,000 states the speed ratio fell from 16.54 at five requests to 0.81 at 100.

\subsection{Computation spends the same clock}
\label{app:latch}
The decisive clock is the time left until the actuator latches a command. On 256 exact box layouts we charged measured computation to this clock. Missing the latch forced a zero input for one tick. We compared incremental component search, rebuilding the same graph every tick and exhaustive subset testing with a common continuation center. All reached 90.14\% with unlimited time. With only 0.10 ms available they reached 89.18\%, 78.69\% and 75.27\%. The incremental advantage over rebuilding was 10.49 points $[8.62,12.42]$. At 0.25 ms it fell to 0.58 points. From 0.5 through 40 ms the success rates agreed. Incremental search therefore matters when the budget is a small fraction of the control period.

\paragraph{Choosing an upgrade.}
In a synthetic five-command task with four targets the agent could buy one of three upgrades at equal price. A second noisy bit, one additional revision opportunity and extra final motion yielded 75.47\%, 81.05\% and 77.39\% respectively across 4,096 experiments. Choosing by predicted compatible mass before observing the reports reached 83.08\%, a 2.03-point gain over always buying revision $[1.80,2.26]$. Even the least valuable fixed upgrade was uniquely best on 341 layouts.

\subsection{Model uncertainty}
\label{app:uncertainty}
Suppose two systems share the same admissible public-history controllers, and for every such controller the terminal discrepancy in each axis is at most $\eta$ under the coupled scenario. Let $V_-,V_+$ be nominal optima for boxes eroded and expanded by $\eta$, treating empty erosions as infeasible. Then $V_-\le V_{\rm real}\le V_+$, and the eroded-box optimizer has regret at most $V_+-V_-$. This follows by inclusion for every controller followed by maximization. If the bounds hold jointly except on an event of probability at most $\delta$ for each controller compared, the regret bound increases by $2\delta$. If the allowed motions themselves change, one needs inner and outer feasible families too. A fixed linear contact mode with convex state restrictions admits convex feasibility tests on the full contingent action vector. In dimension $d$ a minimal infeasible subfamily of convex request constraints on that vector has size at most $d+1$ by Helly's theorem, intersecting each with the common admissible set, which is assumed convex and nonempty. The dimension is that of the shared decision variables.

\section{A full-duplex model in the loop}
\label{app:duplex}
\noindent\emph{Extends Section~\ref{sec:moment}. A model that listens while it speaks, connected to a moving arm.}\par\smallskip
\paragraph{Scenarios.}
A Fetch arm reaches for one of four sites, A to D, in 128 layouts. In 40 the caller changes the request, in 40 narrows it to two sites and then to one, in 32 changes it twice, and in 16 leaves it unchanged. From the starting hand the sites lie at $(17,0,0)$, $(5,-21,-4)$, $(-17,13,-2.5)$ and $(16,19,-3.5)$ cm. Each layout rotates them horizontally by a uniform angle in $[-.1,.1]$ radians and adds uniform noise in $[-.8,.8]$ cm per coordinate. Completion requires the hand to end within 5 cm of the requested site after 8 s.

\paragraph{Live sessions.}
Each run is a separate \texttt{gemini-live-duplex-1} session~\citep{GoogleDuplex} over one WebSocket. The client sends an 8 s spoken English recording at 16 kHz in 100 ms packets and a camera image about once per second. The model is told to name a target by saying Command and its letter, to keep listening while it speaks and to announce a correction at once. The controller reads only these spoken commands. We count a command as right if it names the final site after the deciding word has ended. Speech overlaps when a nonsilent model packet arrives while the deciding word is being sent. This happened in 82 sessions under pursuit, 84 under rolling MPC and 85 under StreamingRUA.

\paragraph{Control.}
The arm runs 200 steps of 40 ms in 8 s of wall time and never waits for the model. A new command can enter every 250 ms, giving 32 control ticks. The planners use a prior of .4 on the site named first and .2 on each other site, a tolerance of 2.5 cm per coordinate and an assumed report at tick 21. Pursuit follows the latest command. Rolling MPC enumerates all 15 subsets of sites. From tick 21 all three follow the latest command with the same feedback. In every layout each site is reachable alone, and with a report at tick 21 the four are not jointly reachable.

\paragraph{Measuring the last reversible moment.}
We replay each session in the simulator and, from the state at every tick, try three feedback gains toward the final site. The last tick from which one of them completes the request is the measured moment. All 384 replays reproduced the live outcome. The box model predicted these moments from the layouts before the first session. Over all 128 layouts it predicted a gain of 0.73 s over pursuit and the measured gain was 0.68 s $[0.48,0.90]$, with the sign right in 123. All 72 predicted extensions occurred. On the revisions StreamingRUA and rolling MPC differed by $-0.02$ s $[-0.11,0.05]$.

\paragraph{Commands and completion.}
Table~\ref{tab:duplex} gives the results. Right commands came in 76, 74 and 69 of 112 revised sessions under pursuit, rolling MPC and StreamingRUA, and 75, 71 and 68 of them after the last reversible moment. All three completed the 16 unchanged requests. For the replays with earlier commands, each layout's three recorded command streams drive all three controllers, moved forward by 500 ms but never before the deciding word begins. StreamingRUA gained 5.95 points over pursuit $[0.89,11.32]$ and 1.79 over rolling MPC $[-1.49,5.65]$. With the right command at the first tick after the deciding word the gains were 25.0 $[12.5,37.5]$ and 4.46 $[-4.46,13.39]$. With the final request revealed at tick 21 they were 40.18 $[25.89,54.46]$ and 0.89 $[-10.71,11.61]$. Intervals resample layouts 10,000 times.

\begin{table}[ht]
\centering\small\setlength{\tabcolsep}{3pt}
\caption{\textbf{Three controllers with a full-duplex model.} 112 spoken revisions. Pursuit follows the latest command. The last two rows are replays with earlier commands.}
\label{tab:duplex}
\fits{\begin{tabular}{lrrr}\hline
&Pursuit&Rolling MPC&StreamingRUA\\\hline
Last reversible moment (s)&4.34&5.15&5.12\\
Planning per episode (ms)&1.8&61.9&7.5\\
Completed, live&1/112&3/112&1/112\\
Completed, 500 ms sooner&5.7\%&9.8\%&11.6\%\\
Completed, command at word end&37.5\%&58.0\%&62.5\%\\\hline
\end{tabular}}
\end{table}

\section{Seeds and software}
\label{app:repro}
The Fetch environments use Gymnasium Robotics 1.4.3, Gymnasium 1.4.0 and MuJoCo 4.2.0. The RoboSuite environments use version 1.5.1 with MuJoCo 3.3.7 and the default Panda controller at 20 Hz. Calibration and development layouts are disjoint from the final layouts. Table~\ref{tab:seeds} lists them.

\begin{table}[ht]\centering\footnotesize\setlength{\tabcolsep}{3pt}
\caption{Seeds of the reported experiments.}
\label{tab:seeds}
\begin{tabular}{@{}l>{\raggedright\arraybackslash}p{.45\linewidth}>{\raggedright\arraybackslash}p{.38\linewidth}@{}}\hline
& Experiment & Seeds\\\hline
\ref{app:law} & Exact comparison, 20,000 random problems & 20261221\\
\ref{app:pulse} & Pulse calibration & 190000--190003\\
\ref{app:pulse} & Fixture layouts, robot starts & 0--511, from 220000\\
\ref{app:pulse} & Paired rule substitution & 10000--10255\\
\ref{app:pulse} & Changed servo, tie enumeration & 30000--30095, 230000\\
\ref{app:pulse} & Meta-World reach-v3 & 62000--62511\\
\ref{app:reserve} & Reserve on Panda, two arms & 730000--730255, 52000--52127\\
\ref{app:forecast} & First test, delay curve & 713000--714023, 720000--721023\\
\ref{app:language} & Camera and language model, public-position transfer & 65000--65511, 740000--740127\\
\ref{app:push} & FetchPush, calibration, development and test & 20000--21023, 30000--30255, 40000--41023\\
\ref{app:push} & FetchPush, intervention and window & 60000--60511, 74000--74127, 75000--75255, 76000--76511\\
\ref{app:push} & Receding-horizon comparison & 90000--90063\\
\ref{app:push} & RoboSuite lifting, calibration and test & 2100--2355, 3000--3511\\
\ref{sec:jitter} & Aperture, discovery and confirmation & 71200--71231, 892000--892255\\
\ref{sec:jitter} & Translating bracket & 730192\\
\ref{app:latch} & Deadline test, choice of upgrade & 58000--58255, from 119900\\
\ref{app:duplex} & Full-duplex sessions & 830000--830127\\\hline
\end{tabular}
\end{table}

\paragraph{Language models.}
Local models are Qwen2.5-0.5B-Instruct \texttt{7ae55760}, Qwen2.5-1.5B-Instruct \texttt{989aa798}, OLMo-2-0425-1B-Instruct \texttt{48d788ec} and SmolLM2-1.7B-Instruct \texttt{31b70e2e}, decoded greedily. The live services are Gemini Live Robotics ER 2 Streaming Preview, Gemini Live Duplex 1 at low thinking level and GPT-6.3 Astra at high reasoning effort.

\paragraph{Contact menus.}
On FetchPush, public features contain the disclosure tick, relative positions and distances, directions to both goals, their dot product and projections of the gripper offset. The estimator has 128 extremely randomized regression trees with minimum leaf size four. In the lifting task a scripted instruction at tick 12, 20 or 28 selects one of two cubes, whose center must rise by at least 8 cm by tick 60.

\section*{Research assistance}
Frozen language models interpreted instructions in the experiments described above. AI coding and reasoning assistants contributed to mathematical development, implementation, experiment orchestration, drafting and internal review.
\end{document}